\pdfoutput=1
\documentclass[11pt]{article}

\usepackage[preprint]{acl}
\usepackage{times}
\usepackage{latexsym}

\usepackage[T1]{fontenc}
\usepackage[utf8]{inputenc}

\usepackage{microtype}
\usepackage{inconsolata}
\usepackage{listings}

\usepackage{graphicx}
\usepackage{booktabs}
\usepackage{array}
\usepackage{multirow}
\usepackage{xspace}
\usepackage{hyperref}
\usepackage{url}
\usepackage{algorithm}
\usepackage{algpseudocode}

\usepackage{amsmath,amsfonts,bm}

\def\eqref#1{equation~\ref{#1}}

\def\1{\bm{1}}

\DeclareMathAlphabet{\mathsfit}{\encodingdefault}{\sfdefault}{m}{sl}
\SetMathAlphabet{\mathsfit}{bold}{\encodingdefault}{\sfdefault}{bx}{n}

\newcommand{\KL}{D_{\mathrm{KL}}}

\newcommand{\method}{SOMem\xspace}

\title{Guarding Memory Validity: Learning Joint Schema and Content Maintenance for Trustworthy Self-Evolving Agents}

\author{
  Zheng Jia$^{\mathbf{1}}$ \quad Mengke Chen$^{\mathbf{2}}$ \quad Kangliang Liu$^{\mathbf{3}}$ \quad Yuhan Ye$^{\mathbf{4}}$ \quad Chen Liu$^{\mathbf{2}}$ \quad Xiaohong Weng$^{\mathbf{4}}$ \\
  \textbf{Xinran He$^{\mathbf{2}}$ \quad Huanmin Xu$^{\mathbf{2}}$ \quad Qiutong Pan$^{\mathbf{2}}$ \quad Haiwei Wang$^{\mathbf{2}}$ \quad Min Zhong$^{\mathbf{2}}$ \quad Xianwei Xue$^{\mathbf{2}}$} \\[4pt]
  \normalsize $^{1}$Fudan University, Shanghai, China \quad $^{2}$Baidu Inc., Beijing, China \\
  \normalsize $^{3}$Renmin University of China, Beijing, China \quad $^{4}$Tsinghua University, Beijing, China \\[2pt]
  \normalsize\texttt{jiazheng03@baidu.com}
}

\begin{document}

\maketitle

\begin{abstract}
Self-evolving agents learn continually by updating persistent memory without changing model weights, yet flawed edits remain trusted across turns and compound into memory self-pollution.
Existing systems rely on coarse CRUD overwrites over fixed or heuristic schemas, leaving edits irreversible and untraceable.
We propose \method, a unified framework that guards memory validity by jointly maintaining schemas and versioned content under a single policy so both layers mutually verify and repair each other.
\method structures memory as a three-tier hierarchy updated via a three-stage pipeline that adapts schemas and content versions incrementally while consolidating redundant structure periodically.
To train this policy, we introduce Schema-Conditioned Policy Optimization (SCOPO), which evaluates intermediate memory states for semantic validity and schema health, penalizing error persistence beyond sparse terminal outcomes.
On long-term memory benchmarks, \method surpasses competing baselines overall, with strong gains on contradiction resolution, summarization, and selective memory access.
Resources will be available upon acceptance.
\end{abstract}

\section{Introduction}
\label{sec:intro}

Persistent memory has become the foundation for continual learning and self-improvement in large language model (LLM) agents, enabling them to accumulate and build upon past experience across multi-session interactions without updating model weights~\citep{packer2023memgpt,park2023generativeagents,zhong2024memorybank,gutierrez2025hipporag2}.
As user facts and contexts evolve over long horizons, however, this same compounding mechanism exposes persistent memory to \emph{self-pollution}, where outdated claims, mistaken overwrites, or unresolved contradictions remain trusted and gradually corrupt later decisions~\citep{wu2024longmemeval,tavakoli2025beam,tao2026memconflict,he2026memoryarena}.
Guarding memory validity against such self-pollution requires comparing each new claim against relevant prior records, which relies heavily on how memory is organized~\citep{gutierrez2024hipporag,pan2025secom,xu2025amem}.
At the same time, as facts accumulate and evolve, the memory organization must adapt alongside its content so that related versions stay grouped and errors do not go uncorrected~\citep{lv2026allmem,xu2026learning}.
Trustworthy continual agents therefore require jointly maintaining both memory schemas and memory content.

\begin{figure}[t]
  \centering
  \includegraphics[width=\linewidth]{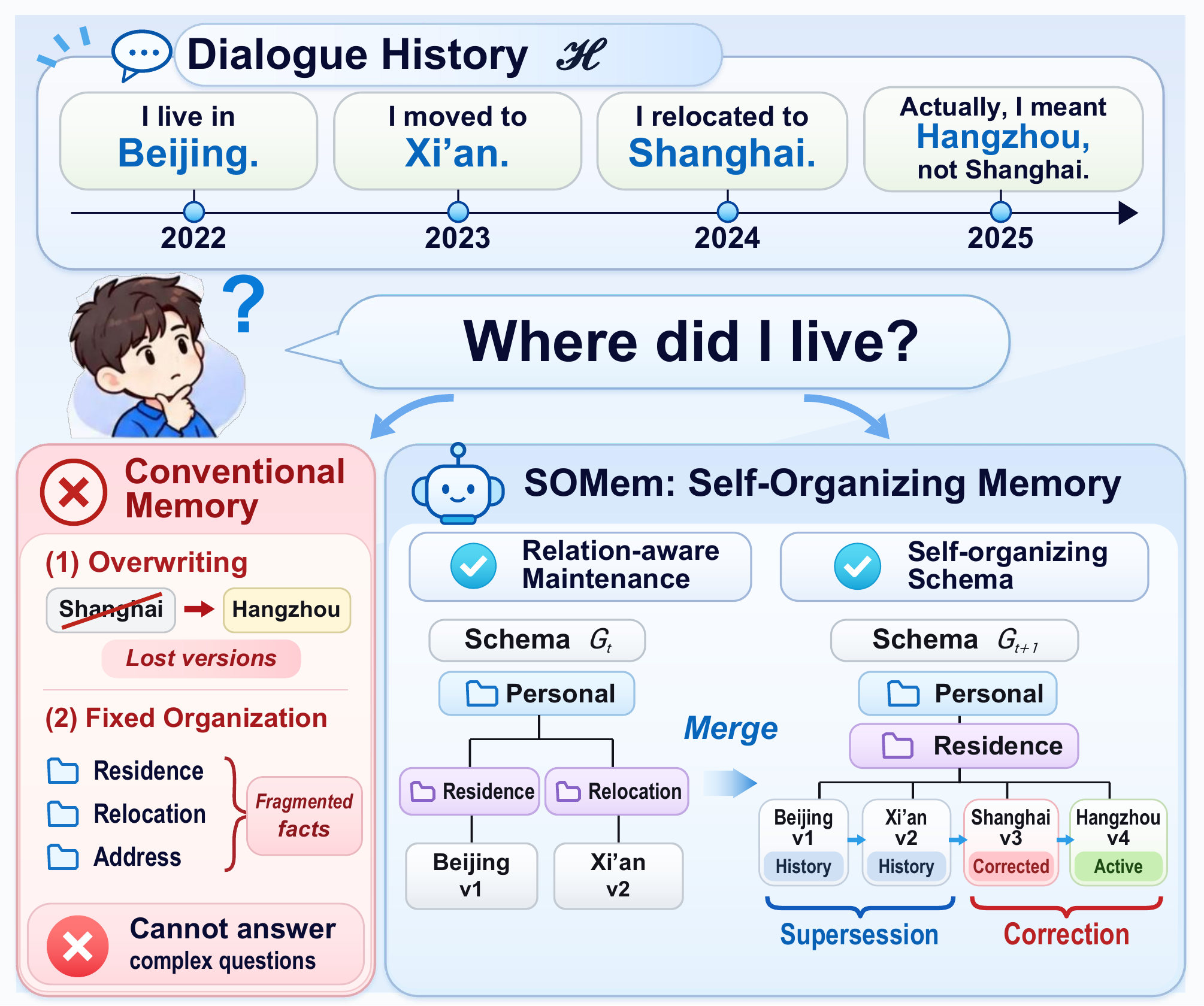}
  \caption{Coarse overwrite updates over static or heuristic schemas allow content and structural errors to go uncorrected, whereas \method guards memory validity by jointly maintaining schemas and versioned content in a unified hierarchy.}
  \label{fig:intro}
\end{figure}

Existing memory systems fall short along both dimensions and lack coordination between them.
At the content layer, most methods reduce incoming information to coarse CRUD operations or binary validity flags~\citep{packer2023memgpt,zhong2024memorybank,chhikara2025mem0,kang2025memoryos,li2025memos}.
Such overwrites collapse distinct updates such as correction, supersession, and conflict while erasing version provenance, forcing premature binary choices on uncertain contradictions and silently destroying valid history without recovery~\citep{tao2026memconflict}.
At the schema layer, prior approaches typically rely on rigid schemas with predefined categories or heuristic clustering and similarity rules~\citep{gutierrez2024hipporag,pan2025secom,kang2025memoryos,li2025memos}.
Static categories struggle with emerging topics, while fixed heuristics apply uniform thresholds across uneven topic densities and drifting histories, either grouping unrelated facts into false conflicts or scattering related versions across fragmented slots and degrading long-horizon conflict resolution~\citep{wu2024longmemeval,hu2026memoryagentbench}.
Even recent systems that dynamically link notes or topologies~\citep{xu2025amem,lv2026allmem}, learn textual guidelines~\citep{xu2026learning}, or optimize CRUD and context-curation policies~\citep{zhou2025mem1,zhang2025memact,yan2025memoryr1,huo2026atommem,yu2026agentic} still separate explicit schema evolution from versioned conflict tracking and lack periodic maintenance, leaving single-layer mistakes uncorrected.

Nevertheless, realizing joint schema and content maintenance poses three core challenges.
\textbf{(1) Coordinating heterogeneous layers.} The content layer maintains the states and relations of individual memory entries, whereas the schema layer governs how those entries are organized efficiently~\citep{xu2026learning}.
The challenge lies in designing a unified mechanism that drives both layers to co-evolve.
\textbf{(2) Maintaining non-destructive versions.} Long-horizon interactions involve temporal supersession, error correction, and unresolved contradiction, where destructive overwrites erase history and prevent error recovery~\citep{wu2024longmemeval,tavakoli2025beam,tao2026memconflict}.
Yet retaining historical and pending versions alongside active entries increases storage complexity and risks cross-group inconsistency as the schema grows.
Therefore, it is important to preserve fine-grained version lineage without compromising schema health and global consistency.
\textbf{(3) Supervising joint updates.} Optimizing schema and content maintenance together requires evaluating both semantic validity and schema health throughout an interaction.
However, existing learned methods rely on sparse terminal outcomes~\citep{yu2026memagent,yan2025memoryr1,huo2026atommem} that cannot penalize how long errors persist in memory, while recent credit-assignment approaches still assume fixed schemas and leave schema health unaddressed~\citep{yan2026memoryr2,yang2026trustmem}.
Establishing a dense, process-level signal that jointly supervises both dimensions thus remains challenging.

To address these challenges, we propose \textit{Self-Organizing Memory} (\method), a unified framework that integrates schema and content maintenance within a single agent policy (Figure~\ref{fig:intro}).
\method structures memory as a three-tier Directory--Attribute--Entry hierarchy, where directories and attributes are self-organized rather than predefined and entries are versioned rather than overwritten.
Through a three-stage pipeline combining schema-wise updates with periodic maintenance, the agent records incoming facts non-destructively, resolves cross-attribute conflicts, and consolidates redundant structure to preserve schema health.
To train this policy beyond sparse terminal outcomes, we further propose \textit{Schema-Conditioned Policy Optimization} (SCOPO), which pairs a supervised cold start with reinforcement learning guided by intermediate-state rewards for semantic validity and schema health, calibrating memory organization while directly penalizing persistent errors.
Evaluations on multi-session dialogue benchmarks show that \method surpasses competing baselines overall, especially on evolving facts, validating joint schema and content maintenance.

Our main contributions are as follows:
\begin{itemize}
  \item \textbf{Joint schema and content maintenance.} We introduce \method, a unified framework that moves beyond fixed schemas and destructive overwrites, enabling memory organization and versioned content to co-evolve and curb memory self-pollution.
  \item \textbf{Schema-conditioned policy optimization.} We propose SCOPO, which replaces sparse terminal rewards with dense supervision over intermediate memory states, jointly enforcing semantic validity and schema health so errors are corrected before they compound.
  \item \textbf{Strong empirical gains and scalability.} Across long-horizon memory benchmarks, \method outperforms competing baselines overall, delivers large gains on evolving and conflicting knowledge, and scales to stronger backbones with compact, selective access.
\end{itemize}

\section{Related Work}
\label{sec:related}

\subsection{Memory Organization and Evolution}

Long-term memory enables LLM agents to retain facts and experience across sessions, either through operating-system-style storage tiers and eviction rules~\citep{packer2023memgpt,park2023generativeagents,zhong2024memorybank,kang2025memoryos,li2025memos} or retrieval-grounded stores over consolidated facts, knowledge graphs, and dialogue segments~\citep{chhikara2025mem0,gutierrez2024hipporag,gutierrez2025hipporag2,pan2025secom}.
Most of these systems assume a fixed or heuristic organization and update content by overwriting existing records, which erases version provenance and prevents reliable conflict recovery.
More recent systems allow memory structure to adapt, either by linking notes and restructuring topologies~\citep{xu2025amem,lv2026allmem} or by refining natural-language organization guidelines~\citep{xu2026learning}.
However, these approaches still decouple structural adaptation from explicit versioned conflict tracking and lack periodic maintenance to curb drift as memory grows.
In contrast, \method models the Directory--Attribute--Entry hierarchy as a self-organized schema paired with version states and typed evolution relations, enabling schema and content to co-evolve without overwriting conflicting claims.

\subsection{Learned Policies and Memory Benchmarks}

Another line of work trains agents to manage memory via reinforcement learning rather than fixed heuristics, optimizing CRUD updates or context curation from terminal task outcomes~\citep{yu2026memagent,yan2025memoryr1,huo2026atommem,yu2026agentic}.
Recent credit-assignment methods further introduce finer-grained transition or temporal feedback to stabilize long-horizon updates~\citep{yan2026memoryr2,yang2026trustmem}.
Despite these advances, learned policies still operate over fixed schemas or flat stores and leave schema health unaddressed.
By contrast, SCOPO supervises intermediate memory states for both semantic validity and schema health, aligning memory organization with factual accuracy while directly penalizing persistent errors (Table~\ref{tab:method-comp} in Appendix~\ref{app:impl}).
This joint formulation directly targets long-horizon conflict handling, where temporal supersession, error correction, and unresolved contradictions remain major failure modes~\citep{tao2026memconflict}.
Recent benchmarks probe these capabilities across multi-session question answering~\citep{maharana2024locomo,wu2024longmemeval}, reflective and incremental interaction~\citep{tan2025membench,hu2026memoryagentbench,he2026memoryarena}, and long-horizon dialogues where contradiction resolution is the most challenging dimension~\citep{tavakoli2025beam}.

\section{Method}
\label{sec:method}

\begin{figure*}[t]
  \centering
  \includegraphics[width=\linewidth]{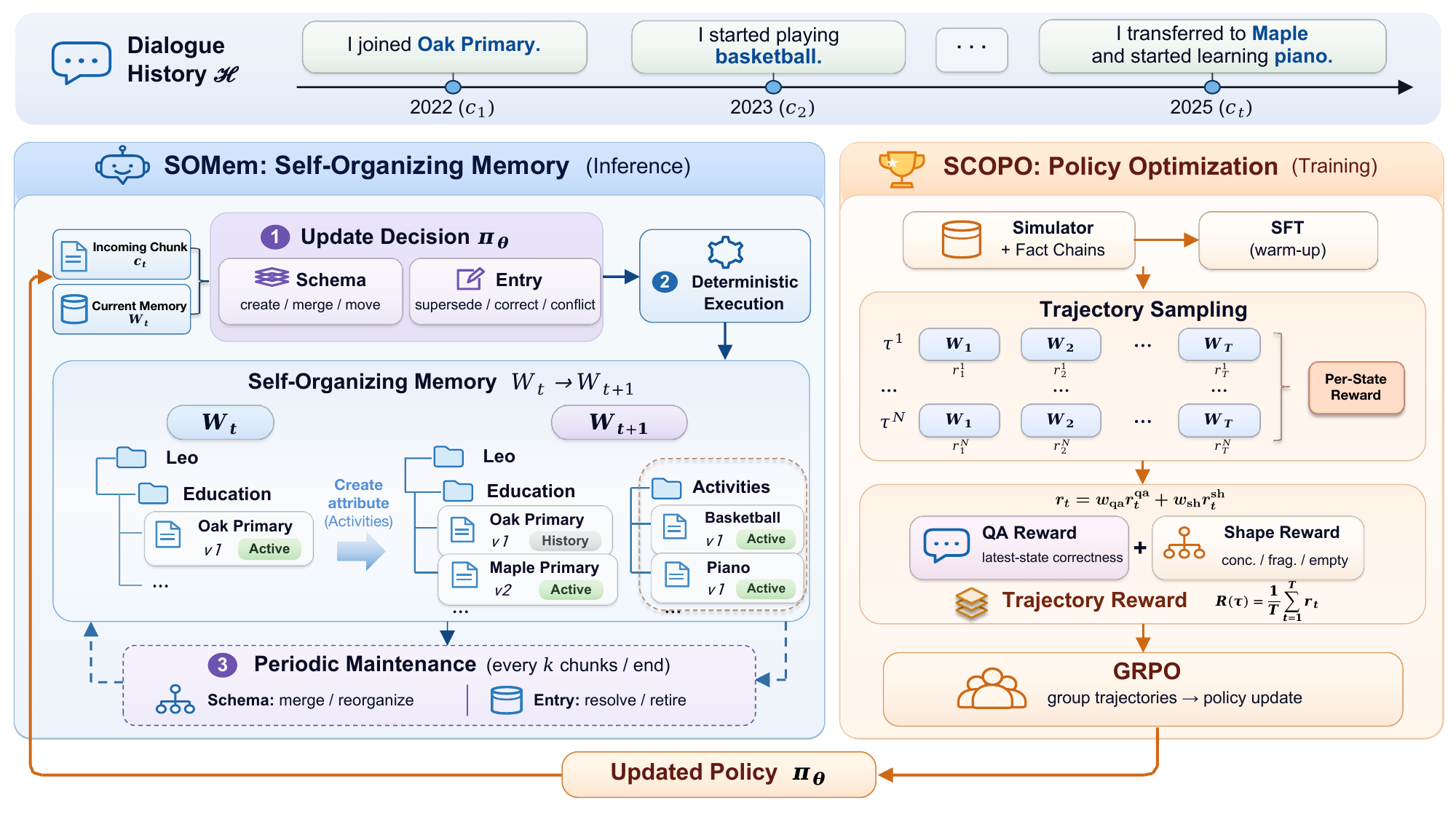}
  \caption{Overview of \method (left) and SCOPO (right). \method jointly maintains schemas and versioned content in a three-tier Directory--Attribute--Entry hierarchy under a unified policy and deterministic executor, preserving superseded facts as history rather than overwriting them. SCOPO optimizes this policy with GRPO by evaluating semantic validity and schema health across intermediate memory states.}
  \label{fig:overview}
\end{figure*}

We propose \textit{Self-Organizing Memory} (\method), a unified framework that guards the validity of persistent memory over continual interaction.
As illustrated in Figure~\ref{fig:overview}, \method organizes memory into a three-tier hierarchy with coupled schema and content layers (Section~\ref{sec:method:formulation}), and updates both jointly through a three-stage pipeline combining schema-wise updates with periodic maintenance (Section~\ref{sec:method:pipeline}).
To optimize this unified policy, we train \method with SCOPO by evaluating semantic validity and schema health across intermediate memory states (Section~\ref{sec:method:scopo}).

\subsection{Problem Formulation}
\label{sec:method:formulation}

We consider a long-horizon interactive setting in which a user converses with an agent across extended sessions.
To process the growing dialogue sequentially, we partition it into chunks, denoting the $t$-th chunk by $c_t$ and the interaction history up to step $t$ by $\mathcal{H}_t=\{c_1,c_2,\dots,c_t\}$.
At each step, the agent maintains a persistent memory $W_t$ structured as a three-tier Directory--Attribute--Entry hierarchy spanning two coupled layers, namely a schema layer and a content layer:
\begin{equation}
W_t=(G_t,M_t)
\label{eq:memory}
\end{equation}
The schema layer $G_t=(D_t,A_t,\rho_t)$ spans the upper two tiers, consisting of directories $D_t$, attributes $A_t$, and a mounting relation $\rho_t$ that assigns each attribute to exactly one directory to govern memory organization.
The content layer $M_t=(\mathcal{E}_t,\mu_t)$ occupies the bottom tier, consisting of versioned entries $\mathcal{E}_t$ and a mapping $\mu_t$ that links each entry to its attribute, where each entry records an atomic claim together with its version state and evolution relations.
Although this three-tier form is fixed, directories and attributes in $G_t$ are created and reorganized dynamically over time, enabling the schema to adapt without predefined categories.

At step $t$, an answer agent $\mathcal{A}$ responds to a user query $q$ using the current memory, while incoming information in $c_t$ drives memory evolution:
\begin{equation}
W_{t+1}=\mathcal{T}\big(W_t,\ c_t;\ \pi_\theta\big)
\label{eq:evolution}
\end{equation}
where the evolution operator $\mathcal{T}$ is driven by a single policy $\pi_\theta$ that jointly adapts the schema $G_t$ and updates the content $M_t$, unifying both layers into one decision problem.
Our goal is to design and optimize $\mathcal{T}$ so that $W_t$ preserves semantic validity and schema health across long horizons.
Further representation details are provided in Appendix~\ref{app:impl}.

\subsection{\method{}: Joint Schema and Content Maintenance}
\label{sec:method:pipeline}

\method realizes the evolution operator in \eqref{eq:evolution} through three stages, namely update decision, update execution, and periodic maintenance.
The first two stages run on every chunk for schema-wise updates, and the third is triggered periodically to review the full memory state.

\paragraph{Update decision.}
For each incoming chunk $c_t$, the policy extracts atomic claims and inspects the current schema $G_t$ to determine which updates are needed.
Specifically, it decides whether $G_t$ requires a schema update (e.g., creating a missing directory or attribute) to accommodate the extracted claims and assigns each claim to its target attribute for a content update.
If $G_t$ already covers all claims, the schema remains unchanged ($G_{t+1}=G_t$) and only the content update is triggered.

\paragraph{Update execution.}
When a schema update is triggered, the policy issues a schema judgment $a_t^{\mathrm{s}}\sim\pi_\theta(\cdot\mid c_t,W_t)$ specifying how directories and attributes are created, merged, or moved, and a deterministic executor applies it to produce the updated schema:
\begin{equation}
G_{t+1}=\mathrm{Exec}_{\mathrm{s}}\big(G_t,\ a_t^{\mathrm{s}}\big)
\label{eq:schema-exec}
\end{equation}

For the content update, let $x$ be a claim extracted from $c_t$, and let $\mathcal{C}_t(x)\subseteq\mathcal{E}_t$ be the existing entries under the target attribute of $x$ in $G_{t+1}$.
For each $e\in\mathcal{C}_t(x)$, the policy judges a fine-grained relation $\ell_{x,e}\sim\pi_\theta(\cdot\mid x,e,W_t)$ between $x$ and the claim held by $e$, collecting these entry judgments as $a_t^{\mathrm{e}}=\{\ell_{x,e}\}_{e\in\mathcal{C}_t(x)}$.
The executor then applies a fixed transition rule $\delta$ to update entry validity statuses and typed relation edges:
\begin{equation}
M_{t+1}=\mathrm{Exec}_{\mathrm{e}}\Big(M_t,\ \big\{\delta(\ell_{x,e})\big\}_{e\in\mathcal{C}_t(x)}\Big)
\label{eq:entry-exec}
\end{equation}
Each entry carries a validity status of \texttt{active}, \texttt{history}, or \texttt{pending}.
Table~\ref{tab:relations} summarizes the five evolution relations together with their induced status transitions and typed edges.
Unlike overwrite-based stores, this design separates temporal change (\textit{superseded}) from factual error (\textit{corrected}) and keeps unresolved conflicts \texttt{pending} until later evidence arrives.
Because no relation deletes an existing entry, schema-wise updates always satisfy $\mathcal{E}_t\subseteq\mathcal{E}_{t+1}$, keeping the full version lineage auditable and recoverable.
Moreover, because each claim $x$ is compared only against $\mathcal{C}_t(x)$ under its target attribute in $G_{t+1}$, maintaining a coherent schema groups evolving versions of the same fact together for immediate resolution.

\begin{table}[t]
\centering
\caption{Mapping from policy relation judgments ($\ell_{x,e}$) to deterministic version updates between a new claim $x$ and an existing entry $e$.}
\label{tab:relations}
\scriptsize
\setlength{\tabcolsep}{2pt}
\begin{tabular}{@{}lccc@{}}
\toprule
\multirow{2}{*}[-2pt]{\textbf{Policy Judgment} ($\ell_{x,e}$)} & \multicolumn{3}{c}{\textbf{Executor Version Update}} \\
\cmidrule(l){2-4}
 & \textbf{New ($x$)} & \textbf{Old ($e$)} & \textbf{Typed Edge} \\
\midrule
Temporal supersession & \texttt{active} & \texttt{history} (\textit{was valid}) & $e \xrightarrow{\text{superseded}} x$ \\
Retroactive correction & \texttt{active} & \texttt{history} (\textit{never valid}) & $e \xrightarrow{\text{superseded}} x$ \\
Later rejection & \texttt{history} & unchanged & $x \xrightarrow{\text{rejected}} e$ \\
Unresolved conflict & \texttt{pending} & unchanged & $x \overset{\text{conflict}}{\longleftrightarrow} e$ \\
Conditional coexistence & \texttt{active} & unchanged & $x \overset{\text{coexist}}{\longleftrightarrow} e$ \\
\bottomrule
\end{tabular}
\end{table}

\paragraph{Periodic maintenance.}
To handle cross-attribute relations and delayed evidence beyond schema-wise updates, \method triggers periodic maintenance every $k$ chunks and at the end of a trajectory.
The policy reviews $W_{t+1}=(G_{t+1},M_{t+1})$ over the schema and all active and pending entries to issue a maintenance judgment $a_t^{\mathrm{m}}\sim\pi_\theta(\cdot\mid W_{t+1})$, which the executor applies as
\begin{equation}
W_{t+1}'=\mathrm{Exec}\big(W_{t+1},\ a_t^{\mathrm{m}}\big)
\label{eq:maintenance}
\end{equation}
At the content layer, the policy applies the same evolution relations across existing entry pairs to resolve cross-attribute contradictions, adjudicate pending conflicts once evidence accumulates, and retire expired content.
At the schema layer, it merges near-synonymous directories and attributes and relocates misplaced attributes to preserve schema health.
Further execution and prompt details are provided in Appendix~\ref{app:impl} and Appendix~\ref{app:prompts}.

\subsection{SCOPO: Schema-Conditioned Policy Optimization}
\label{sec:method:scopo}

To train the unified policy $\pi_\theta$ beyond sparse terminal outcomes, we propose \textit{Schema-Conditioned Policy Optimization} (SCOPO).
Given a training task, the agent converses with a user simulator while maintaining its memory across chunks $(c_1,\dots,c_T)$, rolling out a trajectory:
\begin{equation}
\tau=\big(W_1, W_2, \dots, W_T\big)
\label{eq:traj}
\end{equation}
where $W_t$ denotes the memory state after chunk $c_t$.
Task construction details appear in Appendix~\ref{app:data}.

\paragraph{Training Paradigm.}
SCOPO trains $\pi_\theta$ in two stages.
First, supervised fine-tuning initializes $\pi_\theta$ to produce valid judgments for schema-wise updates and periodic maintenance.
Second, reinforcement learning further optimizes $\pi_\theta$ using a trajectory-level return aggregated from direct evaluations of every intermediate memory state $W_t\in\tau$.

\paragraph{Schema-Conditioned Reward.}
\label{sec:method:reward}
SCOPO evaluates each intermediate state $W_t$ along two complementary dimensions, namely semantic validity and schema health.

\textbf{(a) QA reward ($r^{\mathrm{qa}}_t$).}
To evaluate semantic validity and ground schema organization in downstream utility, a frozen answer agent $\mathcal{A}$ navigates the Directory--Attribute hierarchy in $W_t$ to select relevant attributes and answers each question $q\in Q_t$ from their entries:
\begin{equation}
r^{\mathrm{qa}}_t=\frac{1}{|Q_t|}\sum_{q\in Q_t} s\big(\mathcal{A}(q,W_t),\,v^\star_{f(q)}(t)\big)
\label{eq:qa}
\end{equation}
where $Q_t$ is the set of questions answerable at step $t$, $v^\star_{f(q)}(t)$ is the latest reference answer for the fact $f(q)$ queried by $q$ at step $t$, and $s\in\{0,\tfrac12,1\}$ scores the answer as wrong, partially correct, or correct.
Achieving high $r^{\mathrm{qa}}_t$ therefore requires both accurate version transitions and coherent grouping of related or conflicting claims under shared attributes.

\textbf{(b) Shape reward ($r^{\mathrm{shape}}_t$).}
To safeguard schema health for efficient retrieval while avoiding judge bias, $r^{\mathrm{shape}}_t$ is computed from structural ratios on $G_t$, penalizing the most severe degeneration to provide a focused signal:
\begin{equation}
r^{\mathrm{shape}}_t=-\max\big(\mathrm{Con}_t,\mathrm{Frag}_t,\mathrm{Empty}_t\big)
\label{eq:shape}
\end{equation}
where $\mathrm{Con}_t$, $\mathrm{Frag}_t$, and $\mathrm{Empty}_t$ measure single-directory attribute concentration, directory over-fragmentation, and the ratio of empty directories, respectively.
Together, these penalties encourage $\pi_\theta$ to maintain a balanced schema that facilitates downstream retrieval.
Detailed definitions and derivations are provided in Appendix~\ref{app:shape}.

SCOPO combines both rewards at each step with weights $w_{\mathrm{qa}}$ and $w_{\mathrm{shape}}$, and averages them over $\tau$ to obtain the trajectory-level return:
\begin{equation}
\mathcal{R}(\tau)=\frac{1}{T}\sum_{t=1}^{T}\big(w_{\mathrm{qa}}\,r^{\mathrm{qa}}_t+w_{\mathrm{shape}}\,r^{\mathrm{shape}}_t\big)
\label{eq:return}
\end{equation}
Averaging over all intermediate states penalizes an erroneous edit across every subsequent step it persists, encouraging early correction without unstable per-step value estimation.

\paragraph{Policy Optimization.}
Starting from the supervised policy, SCOPO maximizes the expected trajectory return
\begin{equation}
\theta^\star=\arg\max_\theta\ \mathbb{E}_{\tau\sim\pi_\theta}\big[\mathcal{R}(\tau)\big]
\label{eq:objective}
\end{equation}
via GRPO, sampling $N$ trajectories $\{\tau_i\}_{i=1}^{N}$ per task and computing group-normalized advantages:
\begin{equation}
\hat A_i=\frac{\mathcal{R}(\tau_i)-\mathrm{mean}\big(\{\mathcal{R}(\tau_j)\}_{j=1}^{N}\big)}{\mathrm{std}\big(\{\mathcal{R}(\tau_j)\}_{j=1}^{N}\big)}
\label{eq:advantage}
\end{equation}
The advantage $\hat A_i$ is broadcast exclusively to memory-judgment tokens across schema-wise updates and periodic maintenance.
The full optimization objective is given in Appendix~\ref{app:algo}.

\section{Experiments}
\label{sec:exp}

\begin{table*}[t]
\centering
\caption{Main results on BEAM (backbone: Qwen3-4B-Instruct). Scores are reported on a 0--100 scale and Overall averages all ten abilities. Best per scale in \textbf{bold}. Abbreviations: ABS = Abstention, CR = Contradiction Resolution, EO = Event Ordering, IE = Information Extraction, IF = Instruction Following, KU = Knowledge Update, MR = Multi-Hop Reasoning, PF = Preference Following, SUM = Summarization, TR = Temporal Reasoning.}
\label{tab:beam-main}
\footnotesize
\setlength{\tabcolsep}{3pt}
\begin{tabular}{llccccccccccc}
\toprule
Scale & Method & ABS & CR & EO & IE & IF & KU & MR & PF & SUM & TR & Overall \\
\midrule
\multirow{6}{*}{100K}
 & Vanilla & 25.00 & 10.62 & 16.50 & 6.56 & 43.75 & 20.00 & 19.38 & 56.67 & 13.02 & 3.75 & 21.52 \\
 & RAG & 65.00 & 21.70 & 18.80 & 49.40 & 35.00 & 38.80 & 49.00 & 63.30 & 14.10 & 12.90 & 36.80 \\
 & A-Mem & 65.00 & 31.58 & \textbf{40.70} & 66.67 & 81.58 & 48.68 & 57.31 & \textbf{92.11} & 37.51 & 32.89 & 55.45 \\
 & Mem0 & 42.50 & 27.50 & 17.61 & \textbf{71.88} & \textbf{85.00} & 52.50 & 60.30 & 91.25 & 41.10 & 37.50 & 52.71 \\
 & \method-Base & \textbf{77.50} & 48.70 & 20.50 & 52.10 & 72.50 & \textbf{57.50} & 56.00 & 86.30 & 49.80 & 27.50 & 54.83 \\
 & \method & \textbf{77.50} & \textbf{58.10} & 31.60 & 67.20 & 82.50 & 50.00 & \textbf{60.60} & 87.19 & \textbf{66.30} & \textbf{47.59} & \textbf{62.84} \\
\midrule
\multirow{6}{*}{500K}
 & Vanilla & 44.29 & 8.57 & 19.16 & 6.41 & 32.74 & 11.19 & 13.52 & 71.55 & 21.42 & 7.62 & 23.65 \\
 & RAG & 61.40 & 20.00 & 19.00 & 40.60 & 26.70 & 37.40 & 33.90 & 66.90 & 28.90 & 17.10 & 35.20 \\
 & A-Mem & 71.43 & 28.21 & 29.69 & 58.67 & 69.05 & 57.14 & 44.93 & 91.67 & 58.40 & 36.43 & 54.56 \\
 & Mem0 & 60.00 & 28.57 & \textbf{31.90} & \textbf{64.65} & \textbf{70.48} & 59.05 & 50.52 & \textbf{92.86} & 57.09 & 38.33 & 55.35 \\
 & \method-Base & 74.39 & 36.80 & 24.70 & 63.20 & 57.50 & 44.50 & 42.40 & 86.80 & 54.20 & 28.80 & 51.31 \\
 & \method & \textbf{75.70} & \textbf{46.40} & 31.00 & 61.40 & 63.30 & \textbf{67.10} & \textbf{56.10} & 88.70 & \textbf{65.10} & \textbf{40.50} & \textbf{59.55} \\
\midrule
\multirow{6}{*}{1M}
 & Vanilla & 33.57 & 10.71 & 16.99 & 12.26 & 53.33 & 2.86 & 25.65 & 67.02 & 21.80 & 4.76 & 24.90 \\
 & RAG & 64.30 & 18.90 & 18.00 & 42.90 & 41.20 & 40.00 & 36.10 & 63.70 & 25.40 & 11.40 & 36.20 \\
 & A-Mem & 57.86 & 29.29 & \textbf{36.33} & 60.81 & 80.51 & 57.35 & \textbf{64.93} & \textbf{86.15} & 52.25 & 29.41 & 55.49 \\
 & Mem0 & 47.14 & 29.29 & 21.80 & \textbf{62.90} & \textbf{81.19} & 58.57 & 63.52 & 83.93 & 53.51 & \textbf{44.29} & 54.61 \\
 & \method-Base & \textbf{70.00} & 32.50 & 21.00 & 55.30 & 63.00 & 47.90 & 51.40 & 79.30 & 56.00 & 20.70 & 49.70 \\
 & \method & 56.20 & \textbf{37.10} & 23.20 & 52.90 & 78.60 & \textbf{60.70} & 63.80 & 80.70 & \textbf{69.20} & 36.60 & \textbf{55.88} \\
\bottomrule
\end{tabular}
\end{table*}

\subsection{Experimental Setup}
\label{sec:exp:setup}

\paragraph{Datasets and Metrics.}
We evaluate on BEAM~\citep{tavakoli2025beam}, which tracks evolving facts across 100K, 500K, and 1M dialogue scales, and LoCoMo~\citep{maharana2024locomo}, which tests multi-session temporal and causal reasoning.
We report all official metrics on both benchmarks, with full evaluation details in Appendix~\ref{app:eval}.

\paragraph{Baselines.}
To ensure a controlled comparison under a shared 4B backbone and million-token context scales, we evaluate against open, reproducible systems spanning four paradigms: \textbf{Vanilla} feeds the entire conversation history directly into the context; \textbf{RAG} retrieves and concatenates relevant history segments at query time without maintaining memory state; \textbf{Mem0}~\citep{chhikara2025mem0} consolidates extracted facts into an editable store; and \textbf{A-Mem}~\citep{xu2025amem} organizes notes into a dynamic evolving graph.
We further include \textbf{\method-Base}, which runs the identical pipeline on the untrained backbone, to directly isolate the effect of SCOPO policy training.
Additional baseline details appear in Appendix~\ref{app:impl}.

\paragraph{Implementation Details.}
All methods use Qwen3-4B-Instruct~\citep{Qwen3} as the backbone.
Retrieval baselines use e5-large-v2~\citep{wang2022e5} with top-10 candidates, except RAG on LoCoMo, which follows the benchmark default (dragon-plus, top-5).
We synthesize 597 SFT and 60 RL trajectories, adding 2,390 short-answer QA instances during SFT to preserve QA capability.
At inference, \method processes dialogues in 4096-token chunks, updating memory after each chunk and triggering periodic maintenance every 4 chunks as well as at the end of each dialogue.
Further implementation details appear in Appendix~\ref{app:impl}.

\subsection{Main Results}
\label{sec:exp:main}

\paragraph{Overall Comparison on BEAM.}
Table~\ref{tab:beam-main} summarizes results on BEAM across 100K, 500K, and 1M tokens, where \method attains the highest Overall score at every context scale (62.84, 59.55, and 55.88).
It exceeds Vanilla and RAG by over 19 points at all scales and surpasses both structured memory frameworks, A-Mem and Mem0, by +7.39, +4.20, and +0.39 Overall points over the strongest baseline at 100K, 500K, and 1M.
Compared with the untrained \method-Base, SCOPO adds +8.01, +8.24, and +6.18 Overall points across the three scales, confirming that policy optimization sustains its gains as dialogue horizons expand.

\begin{figure}[t]
  \centering
  \includegraphics[width=0.94\linewidth]{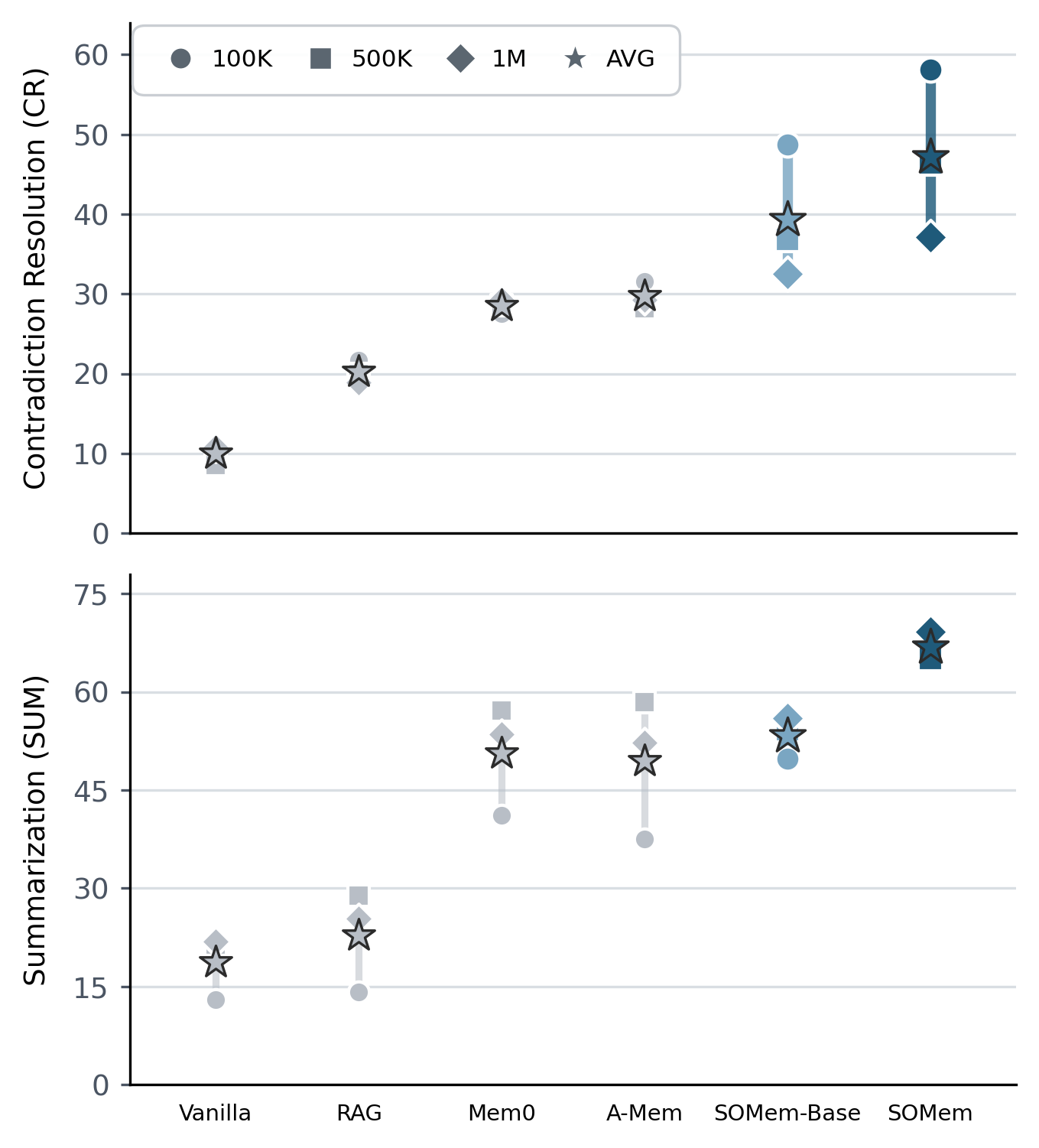}
  \caption{Contradiction resolution (top) and summarization (bottom) on BEAM across 100K, 500K, and 1M scales, with stars marking three-scale averages.}
  \label{fig:beam-cr-sum}
\end{figure}

\paragraph{Gains on Evolving Information.}
The advantage of \method is most pronounced on abilities governed by long-horizon fact evolution and global organization, namely Contradiction Resolution (CR) and Summarization (SUM) in Figure~\ref{fig:beam-cr-sum}.
Across all three scales, \method ranks first on both metrics, averaging 47.2 on CR versus 29.7 for the strongest baseline and 66.9 on SUM versus 50.6.
On CR, even untrained \method-Base surpasses every external baseline at all scales (averaging 39.3), as non-destructive versioning and typed relation links keep conflicting claims explicit rather than overwriting earlier evidence.
On SUM, the Directory--Attribute hierarchy supplies a compact global view whose organization SCOPO refines further, lifting average SUM by +13.5 points over \method-Base and peaking at 69.20 at 1M tokens.

\paragraph{Cross-Benchmark Generalization.}
Table~\ref{tab:locomo} evaluates cross-benchmark generalization on LoCoMo, where \method attains the highest weighted average (48.00) over RAG (47.04), \method-Base (46.30), Mem0 (41.37), Vanilla (40.38), and A-Mem (38.32).
It ranks first overall on Multi Hop (39.90) and Temporal (38.10), outperforms all retrieval and memory baselines on Single Hop (47.40), and together with \method-Base (19.30) exceeds every external baseline by over 50\% on Open Domain (18.40 versus at most 11.97).
Without policy training, \method-Base already surpasses both memory frameworks by 4.9 to 8.0 points overall, and SCOPO adds a further +1.70 points led by Temporal (+3.80) and Adversarial (+3.60).
Although RAG obtains a high Adversarial score (79.37) because retrieval misses bias it toward abstention, it trails \method by 11.69 points on Multi Hop and 6.84 points on Open Domain, underscoring the value of structured schema navigation for multi-session reasoning.

\subsection{Analysis}
\label{sec:exp:analysis}

\paragraph{Memory Structure and Maintenance.}
Execution logs across the 20 BEAM-100K conversations confirm active schema reorganization rather than flat accumulation, recording 575 attribute merges, 146 attribute moves, and 1,542 entry merges.
In the final stores, 76.9\% of all 2,614 entries are preserved as history (70.3\%) or pending (6.6\%) while 23.1\% remain active, with reinforcement (81.7\%), unresolved conflict (7.7\%), and temporal supersession (6.1\%) driving most decisions alongside rarer corrective and conditional relations.
The maintained schemas stay compact, averaging 3.5 directories and 8.6 attributes for 130.7 entries per conversation.
Query-time retrieval therefore navigates roughly twelve schema nodes instead of scanning over a hundred entries, decoupling reading overhead from history length.

\paragraph{Ablation Study and Selective Reading.}
\label{sec:exp:ablation}
To test retrieval efficiency and isolate component contributions under fixed weights, we evaluate \method-Base on BEAM-100K with Top-30\% progressive schema navigation, reading entries only from the top 30\% selected attributes (Table~\ref{tab:ablation}).
Selective reading cuts query context by 57\% ($\sim$7.5K versus 17.3K tokens) while retaining 97\% of full-memory accuracy (53.24 versus 54.83 Overall), and raises Abstention (+20.00, to 97.50) and Event Ordering (+14.80, to 35.30) by filtering irrelevant attributes.

\begin{table}[t]
\centering
\caption{Main results on LoCoMo (Qwen3-4B-Instruct). SH/MH/T/OD/Adv.: Single/Multi Hop, Temporal, Open Domain, Adversarial. AVG is the weighted average over 1,986 questions. Best in \textbf{bold}, second \underline{underlined}.}
\label{tab:locomo}
\footnotesize
\setlength{\tabcolsep}{2pt}
\begin{tabular}{lcccccc}
\toprule
Method & SH & MH & T & OD & Adv. & AVG \\
\midrule
Vanilla & \textbf{48.34} & \underline{39.50} & 33.47 & 11.97 & 37.00 & 40.38 \\
RAG & 43.71 & 28.21 & \underline{37.96} & 11.56 & \textbf{79.37} & \underline{47.04} \\
A-Mem & 40.14 & 32.56 & 24.97 & 11.85 & 53.81 & 38.32 \\
Mem0 & 35.18 & 33.48 & 22.38 & 11.93 & \underline{78.03} & 41.37 \\
\method-Base & 47.30 & 38.20 & 34.30 & \textbf{19.30} & 64.10 & 46.30 \\
\method & \underline{47.40} & \textbf{39.90} & \textbf{38.10} & \underline{18.40} & 67.70 & \textbf{48.00} \\
\bottomrule
\end{tabular}
\end{table}

Under this budgeted setting, we ablate \textbf{w/o Periodic Maintenance} (disabling periodic schema consolidation and cross-attribute conflict review) and \textbf{w/o Explicit Version} (replacing validity statuses and typed edges with overwrite updates).
Removing explicit versioning causes the steepest Overall drop ($-2.01$, to 51.23) and degrades every version-sensitive ability, cutting Knowledge Update by 10.00 points, Abstention by 12.50, Contradiction Resolution by 7.50, Temporal Reasoning by 4.95, and Information Extraction by 4.78.
Disabling periodic maintenance lowers Overall by $-1.18$ (to 52.06) and reveals a clear mechanistic separation.
While isolated updates stay accessible on Knowledge Update (42.50), fragmented attributes and unreviewed cross-attribute conflicts cause steep drops on Abstention ($-15.00$), Information Extraction ($-6.45$), and Contradiction Resolution ($-6.25$), showing that schema health directly governs budgeted retrieval precision and conflict arbitration.

\paragraph{Scaling to a Stronger Backbone.}
\label{sec:exp:scaling}
To test whether the 100K-to-1M attenuation on Qwen3-4B stems from an architectural limit or backbone capacity, we transfer untrained \method-Base to Qwen3.5-9B without policy training (Table~\ref{tab:backbone-scaling}, full 5-method table in Appendix~\ref{app:eval}).
On Qwen3.5-9B, long-context attenuation disappears, with Overall rising +9.01 at both 500K (60.32) and 1M (58.71) to exceed 100K (55.00), led at 1M by Contradiction Resolution (+15.40, zero drop from 500K) and Temporal Reasoning (+33.60).
Across all Qwen3.5-9B baselines, untrained \method-Base leads Contradiction Resolution at every scale (+6.83 to +8.61 over A-Mem), ranks first on 1M Temporal Reasoning (54.30) and 500K Summarization (61.00), and surpasses Mem0 (57.96 and 57.53), RAG (38.08 and 37.10), and Vanilla (24.08 and 24.78) in Overall at 500K and 1M.
Although A-Mem attains higher 9B Overall prior to training, SCOPO adds +6.18 to +8.24 Overall on 4B, confirming that \method scales reliably to million-token dialogues with substantial headroom from policy optimization.

\begin{table}[t]
\centering
\caption{Ablations on BEAM-100K (\method-Base, Top-30\% reading, $\sim$7.5K vs.\ 17.3K tokens/query). Overall averages all 10 abilities (full table in Appendix~\ref{app:eval}). Best in \textbf{bold}.}
\label{tab:ablation}
\scriptsize
\setlength{\tabcolsep}{2.4pt}
\begin{tabular}{@{}lcccccc@{}}
\toprule
Variant & ABS & CR & IE & KU & TR & Overall \\
\midrule
\method-Base (Full) & \textbf{97.50} & \textbf{45.00} & \textbf{49.58} & 40.00 & \textbf{28.75} & \textbf{53.24} \\
\quad w/o Periodic Maint. & 82.50 & 38.75 & 43.13 & \textbf{42.50} & 27.50 & 52.06 \\
\quad w/o Explicit Version & 85.00 & 37.50 & 44.80 & 30.00 & 23.80 & 51.23 \\
\bottomrule
\end{tabular}
\end{table}

\begin{table}[t]
\centering
\caption{Zero-shot transfer to Qwen3.5-9B on BEAM (full table in Appendix~\ref{app:eval}). Bold marks the better 9B score per scale.}
\label{tab:backbone-scaling}
\scriptsize
\setlength{\tabcolsep}{2.2pt}
\begin{tabular}{@{}llccccc@{}}
\toprule
Method (Backbone) & Scale & ABS & CR & SUM & TR & Overall \\
\midrule
\multirow{3}{*}{\method-Base (4B)}
 & 100K & 77.50 & 48.70 & 49.80 & 27.50 & 54.83 \\
 & 500K & 74.39 & 36.80 & 54.20 & 28.80 & 51.31 \\
 & 1M & 70.00 & 32.50 & 56.00 & 20.70 & 49.70 \\
\midrule
\multirow{3}{*}{A-Mem (9B)}
 & 100K & 55.00 & 44.37 & \textbf{47.60} & \textbf{50.00} & \textbf{62.75} \\
 & 500K & 57.14 & 39.29 & 58.60 & 38.02 & \textbf{60.84} \\
 & 1M & 53.57 & 41.07 & \textbf{56.79} & 49.05 & \textbf{61.85} \\
\midrule
\multirow{3}{*}{\method-Base (9B)}
 & 100K & \textbf{72.50} & \textbf{51.90} & 45.60 & 45.00 & 55.00 \\
 & 500K & \textbf{74.30} & \textbf{47.90} & \textbf{61.00} & \textbf{47.60} & 60.32 \\
 & 1M & \textbf{75.00} & \textbf{47.90} & 56.50 & \textbf{54.30} & 58.71 \\
\bottomrule
\end{tabular}
\end{table}

\section{Conclusion}
\label{sec:conclusion}

We introduced \method, a unified framework that guards long-horizon memory validity against self-pollution by jointly maintaining schemas and versioned content under a single policy.
Combining a three-tier Directory--Attribute--Entry hierarchy with deterministic execution across schema-wise updates and periodic maintenance, \method preserves superseded and conflicting claims non-destructively while keeping organization compact.
We further proposed SCOPO to optimize these coupled decisions by supervising intermediate memory states for semantic validity and schema health.
Across BEAM and LoCoMo, \method outperforms long-context, retrieval, and memory-framework baselines, particularly on contradiction resolution, summarization, and temporal reasoning, while ablation, selective-reading, and backbone-scaling analyses confirm the necessity and scalability of joint schema and content maintenance.

\section*{Limitations}

Our study focuses on English textual dialogues, and extending \method to multilingual settings, multimodal observations such as images and audio, or non-conversational agent workflows remains future work.
Structurally, the current Directory--Attribute--Entry hierarchy targets tree-structured semantic organization, whereas supporting densely connected relational graphs or shared memory across multiple interacting agents is left for future exploration.
Finally, SCOPO optimizes memory maintenance over simulated interaction trajectories for semantic validity and schema health, while incorporating online user feedback or explicit privacy-aware forgetting policies represents a natural extension for real-world deployment.

\section*{Ethical Considerations}

This work studies long-term memory management for language-model agents without collecting new human-subject data.
All evaluation datasets are publicly released for research use, and all training trajectories are synthetically generated, so no personally identifying human interaction data are released.
Because persistent agent memory retains user information across sessions, improper handling in real-world deployments could expose sensitive personal details and requires appropriate access control and retention policies.
Adversarially injected or corrupted inputs can also propagate misinformation over long horizons~\citep{dong2025minja}.
Although \method's explicit validity statuses and conflict relations help isolate disputed entries rather than silently overwriting trusted records, defending against targeted memory poisoning remains an active safety problem.

\section*{Acknowledgements}

Generative AI tools were used to assist with experiments and to generate experimental data, including synthetic training data produced through simulated agent interaction.
They were additionally used to aid and polish writing, to support the retrieval and discovery of related work, and to draft parts of this manuscript.
The authors reviewed and verified all AI-assisted text, technical claims, citations, and generated data, and remain responsible for the research design, implementation, experiments, interpretation, and final manuscript.

\bibliography{references}

@article{packer2023memgpt,
  title = {{MemGPT}: Towards {LLMs} as Operating Systems},
  author = {Packer, Charles and Wooders, Sarah and Lin, Kevin and Fang, Vivian and Patil, Shishir G. and Stoica, Ion and Gonzalez, Joseph E.},
  journal = {arXiv preprint arXiv:2310.08560},
  year = {2023},
  doi = {10.48550/arXiv.2310.08560}
}

@inproceedings{park2023generativeagents,
  title = {Generative Agents: Interactive Simulacra of Human Behavior},
  author = {Park, Joon Sung and O'Brien, Joseph C. and Cai, Carrie J. and Morris, Meredith Ringel and Liang, Percy and Bernstein, Michael S.},
  booktitle = {Proceedings of the 36th Annual ACM Symposium on User Interface Software and Technology},
  year = {2023},
  publisher = {Association for Computing Machinery},
  doi = {10.1145/3586183.3606763}
}

@article{zhong2024memorybank,
  title = {MemoryBank: Enhancing Large Language Models with Long-Term Memory},
  author = {Zhong, Wanjun and Guo, Lianghong and Gao, Qiqi and Ye, He and Wang, Yanlin},
  journal = {Proceedings of the AAAI Conference on Artificial Intelligence},
  volume = {38},
  number = {17},
  pages = {19724--19731},
  year = {2024},
  doi = {10.1609/aaai.v38i17.29946}
}

@inproceedings{xu2026learning,
  title = {Learning How and What to Memorize: Cognition-Inspired Two-Stage Optimization for Evolving Memory},
  author = {Xu, Derong and Liu, Shuochen and Luo, Pengfei and Jia, Pengyue and Zhang, Yingyi and Wen, Yi and Deng, Yimin and Zhang, Wenlin and Chen, Enhong and Zhao, Xiangyu and Xu, Tong},
  booktitle = {Proceedings of the 64th Annual Meeting of the Association for Computational Linguistics (Volume 1: Long Papers)},
  pages = {44987--45011},
  year = {2026},
  publisher = {Association for Computational Linguistics},
  doi = {10.18653/v1/2026.acl-long.2084}
}

@inproceedings{yu2026agentic,
  title = {Agentic Memory: Learning Unified Long-Term and Short-Term Memory Management for Large Language Model Agents},
  author = {Yu, Yi and Yao, Liuyi and Xie, Yuexiang and Tan, Qingquan and Feng, Jiaqi and Li, Yaliang and Wu, Libing},
  booktitle = {Proceedings of the 64th Annual Meeting of the Association for Computational Linguistics (Volume 1: Long Papers)},
  pages = {21457--21483},
  year = {2026},
  publisher = {Association for Computational Linguistics},
  doi = {10.18653/v1/2026.acl-long.981}
}

@inproceedings{tavakoli2025beam,
  title = {Beyond a Million Tokens: Benchmarking and Enhancing Long-Term Memory in LLMs},
  author = {Tavakoli, Mohammad and Salemi, Alireza and Ye, Carrie and Abdalla, Mohamed and Zamani, Hamed and Mitchell, J. Ross},
  booktitle = {The Fourteenth International Conference on Learning Representations},
  year = {2026},
  url = {https://openreview.net/forum?id=y59hf5lrMn}
}

@inproceedings{hu2026memoryagentbench,
  title = {Evaluating Memory in LLM Agents via Incremental Multi-Turn Interactions},
  author = {Hu, Yuanzhe and Wang, Yu and McAuley, Julian},
  booktitle = {The Fourteenth International Conference on Learning Representations},
  year = {2026},
  url = {https://openreview.net/forum?id=DT7JyQC3MR}
}

@inproceedings{yu2026memagent,
  title = {{MemAgent}: Reshaping Long-Context {LLM} with Multi-Conv {RL}-based Memory Agent},
  author = {Yu, Hongli and Chen, Tinghong and Feng, Jiangtao and Chen, Jiangjie and Dai, Weinan and Yu, Qiying and Zhang, Ya-Qin and Ma, Wei-Ying and Liu, Jingjing and Wang, Mingxuan and Zhou, Hao},
  booktitle = {The Fourteenth International Conference on Learning Representations},
  year = {2026},
  url = {https://arxiv.org/abs/2507.02259}
}

@article{chhikara2025mem0,
  title = {{Mem0}: Building Production-Ready {AI} Agents with Scalable Long-Term Memory},
  author = {Chhikara, Prateek and Khant, Dev and Aryan, Saket and Singh, Taranjeet and Yadav, Deshraj},
  journal = {arXiv preprint arXiv:2504.19413},
  year = {2025},
  doi = {10.48550/arXiv.2504.19413}
}

@inproceedings{kang2025memoryos,
  title = {Memory {OS} of {AI} Agent},
  author = {Kang, Jiazheng and Ji, Mingming and Zhao, Zhe and Bai, Ting},
  booktitle = {Proceedings of the 2025 Conference on Empirical Methods in Natural Language Processing},
  year = {2025}
}

@article{li2025memos,
  title = {{MemOS}: A Memory {OS} for {AI} System},
  author = {Li, Zhiyu and Xi, Chenyang and Li, Chunyu and Chen, Ding and Chen, Boyu and Song, Shichao and Niu, Simin and Wang, Hanyu and Yang, Jiawei and Tang, Chen and Yu, Qingchen and Zhao, Jihao and Wang, Yezhaohui and Liu, Peng and Lin, Zehao and Wang, Pengyuan and others},
  journal = {arXiv preprint arXiv:2507.03724},
  year = {2025},
  doi = {10.48550/arXiv.2507.03724}
}

@inproceedings{gutierrez2024hipporag,
  title = {{HippoRAG}: Neurobiologically Inspired Long-Term Memory for Large Language Models},
  author = {Guti\'errez, Bernal Jim\'enez and Shu, Yiheng and Gu, Yu and Yasunaga, Michihiro and Su, Yu},
  booktitle = {Advances in Neural Information Processing Systems},
  volume = {37},
  year = {2024}
}

@inproceedings{gutierrez2025hipporag2,
  title = {From {RAG} to Memory: Non-Parametric Continual Learning for Large Language Models},
  author = {Guti\'errez, Bernal Jim\'enez and Shu, Yiheng and Qi, Weijian and Zhou, Sizhe and Su, Yu},
  booktitle = {Proceedings of the 42nd International Conference on Machine Learning},
  year = {2025}
}

@inproceedings{pan2025secom,
  title = {On Memory Construction and Retrieval for Personalized Conversational Agents},
  author = {Pan, Zhuoshi and Wu, Qianhui and Jiang, Huiqiang and Luo, Xufang and Cheng, Hao and Li, Dongsheng and Yang, Yuqing and Lin, Chin-Yew and Zhao, H. Vicky and Qiu, Lili and Gao, Jianfeng},
  booktitle = {The Thirteenth International Conference on Learning Representations},
  year = {2025}
}

@inproceedings{xu2025amem,
  title = {{A-Mem}: Agentic Memory for {LLM} Agents},
  author = {Xu, Wujiang and Liang, Zujie and Mei, Kai and Gao, Hang and Tan, Juntao and Zhang, Yongfeng},
  booktitle = {Advances in Neural Information Processing Systems},
  year = {2025}
}

@article{lv2026allmem,
  title = {{All-Mem}: Agentic Lifelong Memory via Dynamic Topology Evolution},
  author = {Lv, Can and Chang, Heng and Tao, Shengyu and Chen, Mingju and Fan, Zhaoxin and Zhang, Ziwei and Guo, Yuchen and Zhou, Shiji},
  journal = {arXiv preprint arXiv:2603.19595},
  year = {2026},
  doi = {10.48550/arXiv.2603.19595}
}

@article{zhou2025mem1,
  title = {{MEM1}: Learning to Synergize Memory and Reasoning for Efficient Long-Horizon Agents},
  author = {Zhou, Zijian and Qu, Ao and Wu, Zhaoxuan and Kim, Sunghwan and Prakash, Alok and Rus, Daniela and Zhao, Jinhua and Low, Bryan Kian Hsiang and Liang, Paul Pu},
  journal = {arXiv preprint arXiv:2506.15841},
  year = {2025},
  doi = {10.48550/arXiv.2506.15841}
}

@article{zhang2025memact,
  title = {Memory as Action: Autonomous Context Curation for Long-Horizon Agentic Tasks},
  author = {Zhang, Yuxiang and Shu, Jiangming and Ma, Ye and Lin, Xueyuan and Wu, Shangxi and Sang, Jitao},
  journal = {arXiv preprint arXiv:2510.12635},
  year = {2025},
  doi = {10.48550/arXiv.2510.12635}
}

@article{yan2025memoryr1,
  title = {{Memory-R1}: Enhancing Large Language Model Agents to Manage and Utilize Memories via Reinforcement Learning},
  author = {Yan, Sikuan and Yang, Xiufeng and Huang, Zuchao and Nie, Ercong and Ding, Zifeng and Li, Zonggen and Ma, Xiaowen and Bi, Jinhe and Kersting, Kristian and Pan, Jeff Z. and Schuetze, Hinrich and Tresp, Volker and Ma, Yunpu},
  journal = {arXiv preprint arXiv:2508.19828},
  year = {2025},
  doi = {10.48550/arXiv.2508.19828}
}

@article{huo2026atommem,
  title = {{AtomMem}: Learnable Dynamic Agentic Memory with Atomic Memory Operation},
  author = {Huo, Yupeng and Lu, Yaxi and Zhang, Zhong and Chen, Haotian and Lin, Yankai},
  journal = {arXiv preprint arXiv:2601.08323},
  year = {2026},
  doi = {10.48550/arXiv.2601.08323}
}

@article{yan2026memoryr2,
  title = {{Memory-R2}: Fair Credit Assignment for Long-Horizon Memory-Augmented {LLM} Agents},
  author = {Yan, Sikuan and Bahloul, Ahmed and Nie, Ercong and Schwarzmann, Susanna and Trivisonno, Riccardo and Tresp, Volker and Ma, Yunpu},
  journal = {arXiv preprint arXiv:2605.21768},
  year = {2026},
  doi = {10.48550/arXiv.2605.21768}
}

@article{yang2026trustmem,
  title = {{TRUSTMEM}: Learning Trustworthy Memory Consolidation for {LLM} Agents with Long-Term Memory},
  author = {Yang, Tianyu and Paul, Sudipta and Srinivasan, Vijay and Kulkarni, Vivek and Chappidi, Srinivas},
  journal = {arXiv preprint arXiv:2606.25161},
  year = {2026},
  doi = {10.48550/arXiv.2606.25161}
}

@article{tao2026memconflict,
  title = {{MemConflict}: Evaluating Long-Term Memory Systems Under Memory Conflicts},
  author = {Tao, Zhen and Zhao, Jinxiang and Liu, Peng and Xi, Dinghao and Chen, Yanfang and Xu, Wei and Li, Zhiyu},
  journal = {arXiv preprint arXiv:2605.20926},
  year = {2026},
  doi = {10.48550/arXiv.2605.20926}
}

@inproceedings{maharana2024locomo,
  title = {Evaluating Very Long-Term Conversational Memory of {LLM} Agents},
  author = {Maharana, Adyasha and Lee, Dong-Ho and Tulyakov, Sergey and Bansal, Mohit and Barbieri, Francesco and Fang, Yuwei},
  booktitle = {Proceedings of the 62nd Annual Meeting of the Association for Computational Linguistics (Volume 1: Long Papers)},
  pages = {13851--13870},
  year = {2024}
}

@inproceedings{wu2024longmemeval,
  title = {{LongMemEval}: Benchmarking Chat Assistants on Long-Term Interactive Memory},
  author = {Wu, Di and Wang, Hongwei and Yu, Wenhao and Zhang, Yuwei and Chang, Kai-Wei and Yu, Dong},
  booktitle = {The Thirteenth International Conference on Learning Representations},
  year = {2025}
}

@article{tan2025membench,
  title = {{MemBench}: Towards More Comprehensive Evaluation on the Memory of {LLM}-based Agents},
  author = {Tan, Haoran and Zhang, Zeyu and Ma, Chen and Chen, Xu and Dai, Quanyu and Dong, Zhenhua},
  journal = {arXiv preprint arXiv:2506.21605},
  year = {2025},
  doi = {10.48550/arXiv.2506.21605}
}

@article{he2026memoryarena,
  title = {{MemoryArena}: Benchmarking Agent Memory in Interdependent Multi-Session Agentic Tasks},
  author = {He, Zexue and Wang, Yu and Zhi, Churan and Hu, Yuanzhe and Chen, Tzu-Ping and Yin, Lang and Chen, Ze and Wu, Tong Arthur and Ouyang, Siru and Wang, Zihan and Pei, Jiaxin and McAuley, Julian and Choi, Yejin and Pentland, Alex},
  journal = {arXiv preprint arXiv:2602.16313},
  year = {2026},
  doi = {10.48550/arXiv.2602.16313}
}

@article{dong2025minja,
  title = {Memory Injection Attacks on {LLM} Agents via Query-Only Interaction},
  author = {Dong, Shen and Xu, Shaochen and He, Pengfei and Li, Yige and Tang, Jiliang and Liu, Tianming and Liu, Hui and Xiang, Zhen},
  journal = {arXiv preprint arXiv:2503.03704},
  year = {2025},
  doi = {10.48550/arXiv.2503.03704}
}

@article{Qwen3,
  title = {{Qwen3} Technical Report},
  author = {Yang, An and Li, Anfeng and Yang, Baosong and Zhang, Beichen and Hui, Binyuan and Zheng, Bo and Yu, Bowen and Gao, Chang and Huang, Chengen and Lv, Chenxu and others},
  journal = {arXiv preprint arXiv:2505.09388},
  year = {2025},
  doi = {10.48550/arXiv.2505.09388}
}

@article{wang2022e5,
  title = {Text Embeddings by Weakly-Supervised Contrastive Pre-training},
  author = {Wang, Liang and Yang, Nan and Huang, Xiaolong and Jiao, Binxing and Yang, Linjun and Jiang, Daxin and Majumder, Rangan and Wei, Furu},
  journal = {arXiv preprint arXiv:2212.03533},
  year = {2022},
  doi = {10.48550/arXiv.2212.03533}
}

\appendix

\section{Implementation Details}
\label{app:impl}

\subsection{Memory Representation and Execution}

\paragraph{Data Model and Typed Edges.}
\method organizes memory as a dynamic three-tier Directory--Attribute--Entry hierarchy.
Every directory and attribute stores a name, a natural-language description, and its parent link, with each attribute referencing a set of versioned entries.
Node names are not predefined and are created, merged, or relocated by the policy during interaction.
Each entry is represented as a tuple comprising an identifier, value, validity status (\texttt{active}, \texttt{history}, or \texttt{pending}), source, timestamp, turn index, evidence turns, invalidation reason, and typed relation edges.
The invalidation reason applies only to \texttt{history} entries and distinguishes \textit{superseded} (valid when originally stated) from \textit{corrected} (never valid).
Evidence turns track repeated mentions so reinforcing observations update an existing entry rather than duplicating it.
Between entries, \method maintains four typed edges, namely \texttt{superseded\_by}, \texttt{rejected\_by}, \texttt{conflict\_with}, and \texttt{coexist\_with}.
The first two are directed, whereas \texttt{conflict\_with} and \texttt{coexist\_with} are stored symmetrically on both endpoints, with \texttt{coexist\_with} additionally recording the scoping condition under which both claims hold.

\paragraph{Relation Semantics.}
At the content layer, the policy selects among five evolution relations together with \texttt{no\_relation} and \texttt{reinforces}.
\textit{Temporal supersession} marks a newer value as replacing an earlier value that was valid in its own turn.
\textit{Retroactive correction} replaces an earlier value that was never valid.
\textit{Later rejection} preserves the existing entry and archives the contradicting newer claim as rejected.
\textit{Unresolved conflict} retains both claims when current evidence cannot adjudicate between them.
\textit{Conditional coexistence} retains both claims as active under distinct conditions, time ranges, or entities.
At the schema layer, the policy emits structural judgments indicating missing directories or attributes, equivalent nodes, or misplaced attributes.
All structural merges are strictly additive, appending entries from the dropped node into the target without overwriting existing records.

\paragraph{Deterministic Execution and Re-Adjudication.}
Policy judgments are decoupled from state mutations via a deterministic executor that derives exact database operations from fixed lookup rules (Tables~\ref{tab:mapping-schema} and~\ref{tab:mapping-entry}).
Before applying an edit, the executor validates preconditions, status transitions, and edge consistency, and isolates failures so an invalid operation never aborts the remaining batch.
Each chunk is processed in a sequential schema-wise update pass covering claim extraction, schema adequacy verification and optional extension, candidate matching, entry-level relation judgment, cross-candidate consistency checking, and execution.
Four root transitions trigger local re-adjudication, namely promoting a \texttt{pending} entry, retroactive correction, later rejection, and unresolved conflict.
When a root transition occurs, the policy re-evaluates entries reachable via \texttt{conflict\_with} or \texttt{coexist\_with} edges along with sibling entries under the same attribute.

\begin{table*}[t]
\centering
\caption{Schema-level policy judgments and the deterministic operations derived by the executor.}
\label{tab:mapping-schema}
\small
\begin{tabular}{@{} >{\raggedright\arraybackslash}p{0.35\linewidth} >{\raggedright\arraybackslash}p{0.61\linewidth} @{}}
\toprule
Judgment & Derived Executor Operations \\
\midrule
\texttt{needs\_directory(name, desc)} & \texttt{CreateDirectory(name, desc)} \\
\texttt{needs\_attribute(dir, name, desc)} & \texttt{CreateAttribute(dir, name, desc)} \\
\texttt{same\_thing(a, b, keep, desc)} & Dispatched by node type. Two directories invoke \texttt{MergeDirectory(non-keep, keep)}. Two attributes under one directory invoke \texttt{MergeAttribute(dir, non-keep, keep)}. Two attributes under different directories invoke \texttt{MoveAttribute(non-keep.dir, non-keep, keep.dir)} followed by \texttt{MergeAttribute(keep.dir, non-keep, keep)}. Each case also runs \texttt{SetDescription(keep, desc)}. \\
\texttt{belongs\_under(attribute, directory)} & \texttt{MoveAttribute(attr.dir, attr, directory)} \\
\texttt{unrelated} & No operation \\
\bottomrule
\end{tabular}
\end{table*}

\begin{table*}[t]
\centering
\caption{Entry-level policy judgments and the deterministic operations derived by the executor.}
\label{tab:mapping-entry}
\small
\begin{tabular}{@{} >{\raggedright\arraybackslash}p{0.39\linewidth} >{\raggedright\arraybackslash}p{0.57\linewidth} @{}}
\toprule
Judgment & Derived Executor Operations \\
\midrule
No relation, supported & \texttt{CreateEntry(active)} \\
No relation, unsupported & \texttt{CreateEntry(pending)} \\
\texttt{no\_relation(e)} & No operation \\
\texttt{reinforces(e)} with merged value & \texttt{SetValue(e, merged\_value)} and \texttt{AddEvidence(e, turn)} \\
\texttt{reinforces(e)} without merged value & \texttt{AddEvidence(e, turn)} \\
\texttt{temporal\_supersedes(e)} & \texttt{CreateEntry(active)}, \texttt{SetStatus(e, history, superseded)}, and \texttt{Link(e, new, superseded\_by)} \\
\texttt{retroactive\_corrects(e)} & \texttt{CreateEntry(active)}, \texttt{SetStatus(e, history, corrected)}, and \texttt{Link(e, new, superseded\_by)} \\
\texttt{later\_rejected(e)} & \texttt{CreateEntry(history)} and \texttt{Link(new, e, rejected\_by)} \\
\texttt{unresolved\_conflict(e)} & \texttt{CreateEntry(pending)} and \texttt{Link(new, e, conflict\_with)} \\
\texttt{conditional\_coexistence(e)} & \texttt{CreateEntry(active)} and \texttt{Link(new, e, coexist\_with)} \\
\bottomrule
\end{tabular}
\\[3pt]
\footnotesize Reinforcing a \texttt{pending} entry additionally promotes it to \texttt{active}. Expiry, available only during periodic maintenance, transitions an entry to \texttt{history} without creating a replacement.
\end{table*}

\subsection{Chunking, Maintenance, and Rollouts}

\paragraph{Chunking and Maintenance Cadence.}
At inference, dialogues are segmented sequentially into chunks of at most 4096 tokens.
Turns are appended in order and a turn is deferred to the next chunk whenever adding it would exceed the token cap, preventing mid-turn truncation.
Schema-wise updates run once per completed chunk while keeping the memory view frozen across turns inside the chunk.
Periodic maintenance runs every 4 chunks and once more at the end of each dialogue.
It executes schema maintenance over a structural view exposing node names, descriptions, and entry counts (without entry values), followed by content maintenance over all \texttt{active} and \texttt{pending} entries alongside the most recent chunk text.

\paragraph{Rollout Construction.}
Each training rollout loads a task specification together with its fact chains and probing questions, initializes an empty memory store, and alternates dialogue generation with chunk-boundary memory updates.
A user simulator produces user turns from the task storyline while the agent replies conditioned on the frozen chunk-level memory view.
Because memory transitions occur strictly at chunk boundaries, all turns within a chunk observe an identical memory state.

\subsection{Training Setup, Models, and Compute}

\paragraph{Two-Stage SFT and SCOPO.}
Policy initialization proceeds through two supervised fine-tuning stages prior to GRPO.
Stage~1 uses full-parameter tuning on memory-maintenance trajectories, and Stage~2 applies Low-Rank Adaptation (LoRA) on short-answer QA instances to preserve backbone answering fidelity.
SCOPO then optimizes the initialized policy using the combined QA and shape reward with weights $w_{\mathrm{qa}}=0.7$ and $w_{\mathrm{shape}}=0.3$ (Section~\ref{sec:method:reward}).

\paragraph{Models and Compute.}
All auxiliary components remain fixed off-the-shelf models.
The trained policy backbone is Qwen3-4B-Instruct (4B parameters), and zero-shot scaling analyses evaluate Qwen3.5-9B.
Both the LLM judge and the rollout user simulator use DeepSeek-V4.1-Flash (552B parameters) in no-thinking mode.
Synthetic training specifications and probing questions are generated with GPT-5.5 (parameter count undisclosed by the provider).
All training and evaluation runs execute on a single node of eight GB200 GPUs ($\sim$192~GB each) with ZeRO-3 sharding, requiring roughly 2 hours for both SFT stages, 5 hours for GRPO, and 7 hours for full benchmark evaluation.

\paragraph{Hyperparameters.}
Table~\ref{tab:sft-hparams} summarizes the two SFT stages.
GRPO uses a learning rate of $3\times10^{-6}$, batch size 8, 8 rollouts per prompt, KL coefficient $\beta=0.02$, clipping range $\epsilon=0.3$, and 6 optimization steps.
No in-context examples are provided at any decision point.
Hyperparameters were selected by grid search on Qwen3-4B-Instruct using a held-out validation subset.

\begin{table}[t]
\centering
\caption{Hyperparameters for the two supervised fine-tuning stages.}
\label{tab:sft-hparams}
\footnotesize
\setlength{\tabcolsep}{2pt}
\begin{tabular}{@{}lcc@{}}
\toprule
 & Stage 1 & Stage 2 \\
\midrule
Tuning & Full-param. & LoRA ($r$=16, $\alpha$=32) \\
Objective & Maintenance & Short-answer QA \\
Learning rate & $1\times10^{-5}$ & $1\times10^{-4}$ \\
Batch size & 8 & 16 \\
Epochs & 3 & 2 \\
Optimizer & AdamW & AdamW \\
Warmup ratio & 0.03 & 0.03 \\
Max seq.\ length & 131,072 & 32,768 \\
\bottomrule
\end{tabular}
\end{table}

\subsection{Comparison with Related Frameworks}

Table~\ref{tab:method-comp} summarizes architectural distinctions between \method and representative memory frameworks across storage structure, schema evolution, explicit version and conflict modeling, and optimization paradigm.

\begin{table*}[t]
\centering
\caption{Architectural comparison of \method against representative long-term memory frameworks across four design axes.}
\label{tab:method-comp}
\footnotesize
\setlength{\tabcolsep}{3.5pt}
\begin{tabular}{@{} >{\raggedright\arraybackslash}p{0.18\linewidth} >{\raggedright\arraybackslash}p{0.17\linewidth} >{\raggedright\arraybackslash}p{0.17\linewidth} >{\raggedright\arraybackslash}p{0.20\linewidth} >{\raggedright\arraybackslash}p{0.19\linewidth} @{}}
\toprule
Method & Storage Structure & Schema Evolution & Version \& Conflict Modeling & Optimization \\
\midrule
Mem0~\citep{chhikara2025mem0} & Flat fact bank (+ optional graph) & Fixed & Overwrite-based (no version lineage) & Prompted / heuristic \\
A-Mem~\citep{xu2025amem} & Dynamic note graph & Dynamic note linking and evolution & Implicit links (no typed conflict states) & Prompted / heuristic \\
Memory-R1~\citep{yan2025memoryr1} & Flat entry bank & Fixed & CRUD ops (\texttt{ADD/UPD/DEL}) & RL (GRPO, outcome reward) \\
AtomMem~\citep{huo2026atommem} & Flat atomic memory bank & Fixed & Atomic CRUD ops & RL (outcome reward) \\
AgeMem~\citep{yu2026agentic} & Unified STM + LTM store & Fixed & CRUD + context ops & RL (unified policy) \\
MemCoE~\citep{xu2026learning} & Guideline-driven bank & Natural-language guideline updates & None (preference focus) & Two-stage textual gradient \\
\midrule
\textbf{\method (Ours)} & Explicit Dir.--Attr.--Entry tree & Mutable schema (create, merge, move) & 5 typed relations + 3 states (non-destructive) & SFT + SCOPO (intermediate-state QA \& shape RL) \\
\bottomrule
\end{tabular}
\end{table*}

\subsection{Schema-Shape Reward: Definitions and Analysis}
\label{app:shape}

\paragraph{Closed-Form Definitions.}
For a schema $G_t=(D_t,A_t,\rho_t)$ at step $t$, let $d=|D_t|$ denote the number of directories, $n_i$ the number of attributes mounted under directory $i\in\{1,\dots,d\}$, $\mathbf{n}=(n_1,\dots,n_d)$, and $n=|A_t|=\sum_{i=1}^{d} n_i$ the total attribute count (notation local to this subsection).
The three structural degeneration ratios are defined as
\begin{align}
\mathrm{Con}_t &= \frac{\max_i n_i}{n} = \frac{\|\mathbf{n}\|_\infty}{n}, \\
\mathrm{Frag}_t &= \frac{|\{i : n_i > 0\}|}{n}, \\
\mathrm{Empty}_t &= \frac{|\{i : n_i = 0\}|}{d},
\end{align}
with $\mathrm{Con}_t=\mathrm{Frag}_t=0$ when $n=0$ and $\mathrm{Empty}_t=0$ when $d=0$.
Here $\mathrm{Con}_t$ penalizes concentration of attributes into a single oversized directory, $\mathrm{Frag}_t$ penalizes over-fragmenting active attributes across excessive directories, and $\mathrm{Empty}_t$ penalizes orphaned directories holding no attributes.
The shape reward penalizes the most severe degeneration in $[-1,0]$:
\begin{equation}
r^{\mathrm{shape}}_t = -\max\big(\mathrm{Con}_t,\mathrm{Frag}_t,\mathrm{Empty}_t\big).
\end{equation}

\paragraph{Optimality of Balanced Hierarchies.}
\method navigates an explicit two-tier Directory--Attribute schema during both candidate matching and query-time retrieval, scanning all $d$ directories followed by at most $\|\mathbf{n}\|_\infty$ attributes inside the selected directory.
The worst-case two-tier lookup cost therefore satisfies
\begin{equation}
d + \|\mathbf{n}\|_\infty \;\ge\; d + \frac{n}{d} \;\ge\; 2\sqrt{n},
\end{equation}
where the first inequality follows from $\|\mathbf{n}\|_\infty \ge \frac{1}{d}\sum_{i=1}^{d} n_i = n/d$ and the second from the AM--GM inequality.
The global optimum $2\sqrt{n}$, or $O(\sqrt{n})$, is attained when $d = \|\mathbf{n}\|_\infty = \sqrt{n}$ with no empty directories.
Both concentration ($\|\mathbf{n}\|_\infty \to n$) and fragmentation ($d \to n$) degrade navigation toward $O(n)$ linear scanning, while empty directories inflate top-level overhead without organizing attributes.
Letting $d_+ = |\{i : n_i > 0\}|$ denote non-empty directories, we further obtain
\begin{align}
\max(\mathrm{Con}_t, \mathrm{Frag}_t)
&= \frac{\max(\|\mathbf{n}\|_\infty, d_+)}{n} \nonumber \\
&\ge \frac{\max(n/d_+, d_+)}{n} \;\ge\; \frac{1}{\sqrt{n}},
\end{align}
showing that $r^{\mathrm{shape}}_t$ achieves its exact maximum $-1/\sqrt{n}$ under the same balanced hierarchy ($\mathrm{Empty}_t=0$ and $d=d_+=\|\mathbf{n}\|_\infty=\sqrt{n}$).

\paragraph{Design Rationale.}
Three properties motivate this formulation.
First, isolating $\mathrm{Empty}_t$ from $\mathrm{Frag}_t$ separates how active attributes are distributed (concentration versus dispersion) from orphaned directories left behind by attribute merges or moves.
Second, using $-\max$ rather than a sum or average avoids dilution because $\mathrm{Con}_t$ and $\mathrm{Frag}_t$ are naturally anti-correlated, concentrating optimization pressure on the dominant structural bottleneck without adding intra-term weight hyperparameters.
Third, $r^{\mathrm{qa}}_t$ ($w_{\mathrm{qa}}=0.7$) and $r^{\mathrm{shape}}_t$ ($w_{\mathrm{shape}}=0.3$) serve complementary roles.
Semantic grouping is supervised by $r^{\mathrm{qa}}_t$ because coherent directories and attributes directly improve probing accuracy under the frozen answer agent, whereas computing $r^{\mathrm{shape}}_t$ from deterministic structural ratios avoids LLM-judge bias while preventing structural collapse without restricting the absolute attribute count.

\section{Algorithms}
\label{app:algo}

Algorithm~\ref{alg:update} details the three-stage memory update executed per chunk (Section~\ref{sec:method:pipeline}), and Algorithm~\ref{alg:grpo} details one SCOPO policy optimization step using clipped GRPO with KL regularization (Section~\ref{sec:method:scopo}).

\begin{algorithm}[t]
\small
\caption{Three-stage memory update for one chunk ($W_t \to W_{t+1}$).}
\label{alg:update}
\begin{algorithmic}[1]
\Require Memory $W_t=(G_t,M_t)$; chunk $c_t$; unified policy $\pi_\theta$; executor $\mathrm{Exec}=(\mathrm{Exec}_{\mathrm{s}},\mathrm{Exec}_{\mathrm{e}})$; maintenance cadence $k$
\Ensure Updated memory $W_{t+1}$
\State Extract atomic claims from $c_t$ and match against $G_t$
\State Sample update decision $a_t=(a^{\mathrm{s}}_t, a^{\mathrm{e}}_t)\sim\pi_\theta(\cdot\mid c_t,W_t)$
\State $G_{t+1} \gets \mathrm{Exec}_{\mathrm{s}}(G_t, a^{\mathrm{s}}_t)$ \Comment{no-op if $G_t$ suffices}
\For{each claim $x$ in $c_t$}
  \State Retrieve candidates $\mathcal{C}_t(x)$ under target attribute in $G_{t+1}$
  \State $\ell_{x,e} \sim \pi_\theta(\cdot\mid x,e,G_{t+1},M_t)$ for $e\in\mathcal{C}_t(x)$
\EndFor
\State $M_{t+1} \gets \mathrm{Exec}_{\mathrm{e}}\big(M_t, \{\delta(\ell_{x,e})\}\big)$ \Comment{deterministic version transitions}
\If{$t \bmod k = 0$ or end of trajectory}
  \State Sample $a^{\mathrm{m}}_t \sim \pi_\theta(\cdot\mid G_{t+1},M_{t+1})$ \Comment{periodic maintenance}
  \State $(G_{t+1},M_{t+1}) \gets \mathrm{Exec}\big((G_{t+1},M_{t+1}), a^{\mathrm{m}}_t\big)$
\EndIf
\State \Return $(G_{t+1},M_{t+1})$
\end{algorithmic}
\end{algorithm}

\begin{algorithm}[t]
\small
\caption{One SCOPO (GRPO) optimization step.}
\label{alg:grpo}
\begin{algorithmic}[1]
\Require Policy $\pi_{\theta_{\mathrm{old}}}$; reference $\pi_{\mathrm{ref}}$; group size $N$; weights $w_{\mathrm{qa}},w_{\mathrm{shape}}$; frozen answer agent $\mathcal{A}$; clip $\epsilon$; KL weight $\beta$
\State Sample $N$ trajectories $\{\tau_i\}_{i=1}^N \sim \pi_{\theta_{\mathrm{old}}}$
\For{each $\tau_i=(W_{i,1},\dots,W_{i,T_i})$}
  \For{$t=1,\dots,T_i$}
    \State Probe $W_{i,t}$ with $Q_t$ via $\mathcal{A}$
    \State $r^{\mathrm{qa}}_{i,t} \gets \frac{1}{|Q_t|}\sum_{q\in Q_t} s\big(\mathcal{A}(q,W_{i,t}),\,v^\star_{f(q)}(t)\big)$
    \State $r^{\mathrm{shape}}_{i,t} \gets -\max(\mathrm{Con}_{i,t},\mathrm{Frag}_{i,t},\mathrm{Empty}_{i,t})$
  \EndFor
  \State $\mathcal{R}(\tau_i) \gets \frac{1}{T_i}\sum_{t=1}^{T_i}\big(w_{\mathrm{qa}}\,r^{\mathrm{qa}}_{i,t} + w_{\mathrm{shape}}\,r^{\mathrm{shape}}_{i,t}\big)$
\EndFor
\State $\hat{A}_i \gets \frac{\mathcal{R}(\tau_i)-\mathrm{mean}_j \mathcal{R}(\tau_j)}{\mathrm{std}_j \mathcal{R}(\tau_j)}$ \Comment{group-normalized advantage}
\State Broadcast $\hat{A}_i$ exclusively to judgment tokens $o_i$ in $\tau_i$
\State Update $\theta$ by maximizing
\Statex \hspace{1.0em} $\displaystyle\frac{1}{N}\sum_{i=1}^{N}\frac{1}{|o_i|}\sum_{m\in o_i}\!\Big[\min\!\big(\rho_{i,m}\hat{A}_i,\,\mathrm{clip}(\rho_{i,m},1\!-\!\epsilon,1\!+\!\epsilon)\hat{A}_i\big)-\beta\,\KL(\pi_\theta\Vert\pi_{\mathrm{ref}})\Big]$
\Statex \hspace{1.0em} where $\rho_{i,m}=\frac{\pi_\theta(o_{i,m}\mid c_{i,m},W_{i,m})}{\pi_{\theta_{\mathrm{old}}}(o_{i,m}\mid c_{i,m},W_{i,m})}$
\end{algorithmic}
\end{algorithm}

\section{Evaluation Details}
\label{app:eval}

\paragraph{BEAM Protocol.}
On BEAM, the 100K split contains 20 conversations while the 500K and 1M splits contain 35 conversations each.
Every conversation includes 20 probing questions spanning ten ability categories with two questions per category, totaling 400, 700, and 700 questions across the three scales.
The Overall score is the unweighted macro average across all ten abilities, with Event Ordering scored via $\tau_{\mathrm{norm}}$ and the remaining nine abilities scored via the benchmark's LLM-judge rubric.

\paragraph{LoCoMo Protocol.}
LoCoMo comprises 10 multi-session conversations with 1,986 question-answer pairs spanning Single Hop, Multi Hop, Temporal, Open Domain, and Adversarial categories.
We follow the benchmark's question-count weighted average (AVG) over all 1,986 questions.

\paragraph{Scoring Scale and Judge Alignment.}
All BEAM scores are reported on a 0--100 percentage scale ($100\times$ the benchmark's $[0,1]$ metric).
Every method in our BEAM evaluations (Vanilla, RAG, Mem0, A-Mem, \method-Base, and \method) is scored identically using the same evaluation script and LLM judge (DeepSeek-V4.1-Flash in no-thinking mode).
Because judge calibration differs from the judge used in \citet{tavakoli2025beam}, absolute scores on rubric-sensitive dimensions such as Contradiction Resolution are higher than the numbers reported in the original BEAM paper and should not be compared directly across different judges, whereas all cross-method comparisons within our tables are strictly controlled under identical evaluation conditions.

\paragraph{Evaluation Runs and Analysis Breakdowns.}
Following standard practice on long-horizon LLM-judge benchmarks, all reported numbers correspond to a single evaluation run under each benchmark's official protocol.
For the selective-reading ablation (Section~\ref{sec:exp:ablation}), Table~\ref{tab:ablation-full} provides the full 10-ability breakdown on BEAM-100K under Top-30\% progressive schema navigation.
For zero-shot backbone scaling (Section~\ref{sec:exp:scaling}), Table~\ref{tab:scaling-full} reports all five methods evaluated on Qwen3.5-9B across 100K, 500K, and 1M scales without policy retraining.

\begin{table*}[t]
\centering
\caption{Full 10-ability ablation results on BEAM-100K using \method-Base under Top-30\% progressive schema navigation ($\sim$7.5K vs.\ 17.3K tokens/query). Overall is the unweighted macro average over all ten abilities. Best per column in \textbf{bold}.}
\label{tab:ablation-full}
\footnotesize
\setlength{\tabcolsep}{3.5pt}
\begin{tabular}{lccccccccccc}
\toprule
Variant & ABS & CR & EO & IE & IF & KU & MR & PF & SUM & TR & Overall \\
\midrule
\method-Base (Full) & \textbf{97.50} & \textbf{45.00} & 35.30 & \textbf{49.58} & 67.50 & 40.00 & 43.43 & \textbf{82.50} & 42.82 & \textbf{28.75} & \textbf{53.24} \\
\quad w/o Periodic Maint. & 82.50 & 38.75 & \textbf{35.52} & 43.13 & 73.75 & \textbf{42.50} & \textbf{50.82} & \textbf{82.50} & 43.67 & 27.50 & 52.06 \\
\quad w/o Explicit Version & 85.00 & 37.50 & 33.80 & 44.80 & \textbf{76.30} & 30.00 & 47.40 & \textbf{82.50} & \textbf{51.30} & 23.80 & 51.23 \\
\bottomrule
\end{tabular}
\end{table*}

\begin{table}[t]
\centering
\caption{Full five-method BEAM comparison on Qwen3.5-9B across 100K, 500K, and 1M scales (untrained \method-Base). RAG uses BM25 retrieval. Best per scale in \textbf{bold}.}
\label{tab:scaling-full}
\scriptsize
\setlength{\tabcolsep}{2.4pt}
\begin{tabular}{@{}llccccc@{}}
\toprule
Scale & Method & ABS & CR & SUM & TR & Overall \\
\midrule
\multirow{5}{*}{100K}
 & Vanilla & 32.50 & 12.50 & 16.75 & 6.25 & 23.29 \\
 & RAG (BM25) & \textbf{85.00} & 24.40 & 20.30 & 16.30 & 38.09 \\
 & Mem0 & 62.50 & 41.88 & 42.62 & \textbf{58.75} & 57.76 \\
 & A-Mem & 55.00 & 44.37 & \textbf{47.60} & 50.00 & \textbf{62.75} \\
 & \method-Base & 72.50 & \textbf{51.90} & 45.60 & 45.00 & 55.00 \\
\midrule
\multirow{5}{*}{500K}
 & Vanilla & 47.14 & 10.71 & 25.00 & 4.29 & 24.08 \\
 & RAG (BM25) & \textbf{82.90} & 24.30 & 25.80 & 20.79 & 38.08 \\
 & Mem0 & 61.43 & 42.14 & 49.93 & \textbf{47.62} & 57.96 \\
 & A-Mem & 57.14 & 39.29 & 58.60 & 38.02 & \textbf{60.84} \\
 & \method-Base & 74.30 & \textbf{47.90} & \textbf{61.00} & 47.60 & 60.32 \\
\midrule
\multirow{5}{*}{1M}
 & Vanilla & 40.71 & 8.57 & 22.75 & 8.10 & 24.78 \\
 & RAG (BM25) & \textbf{77.10} & 23.90 & 24.80 & 19.00 & 37.10 \\
 & Mem0 & 65.00 & 40.00 & 40.83 & 51.90 & 57.53 \\
 & A-Mem & 53.57 & 41.07 & \textbf{56.79} & 49.05 & \textbf{61.85} \\
 & \method-Base & 75.00 & \textbf{47.90} & 56.50 & \textbf{54.30} & 58.71 \\
\bottomrule
\end{tabular}
\end{table}

\section{Training Data Construction}
\label{app:data}

\paragraph{Task Specification and Four-Stage Pipeline.}
All training tasks are synthetically constructed and strictly disjoint from BEAM and LoCoMo, ensuring that no evaluation conversations or questions appear during training.
Each task specification consists of a synthetic user profile, a set of interpersonal relationships, behavioral hard constraints, a multi-topic storyline, preset fact chains, and probing questions.
Dialogues are not pre-stored and are instead generated on the fly during training rollouts as the user simulator follows the storyline while interacting with the agent.
Each specification is produced in four stages.
First, domain seeds are authored manually as a domain label paired with a one- or two-sentence scenario (for example, ``Career transition / Health management'').
Second, GPT-5.5 expands each seed into a full task specification.
Third, an enhancement pass injects the five entry-level evolution relations into fact chains according to preset quotas, planting conflicts implicitly while computing stage-wise reference answers in place from each relation's semantics.
Fourth, probing questions are derived from the same annotations so every question tracks a fact whose latest reference answer $v^\star_{f(q)}(t)$ evolves across turns, including cross-attribute probes testing whether mutually incompatible attributes are detected rather than arbitrarily overwritten.

\paragraph{Domain Coverage and Difficulty Stratification.}
The reinforcement-learning split comprises 60 task sets built from 30 manual domain seeds (two instances per seed).
The supervised fine-tuning split expands to 62 seeds (the same 30 plus 32 additional domains) with 16 instances per seed, yielding 989 task sets.
Of these, 597 trajectories pass automatic quality filtering for Stage~1 SFT, supplemented by 2,390 self-distilled short-answer QA pairs from the untrained backbone for Stage~2 SFT.
All seeds, specifications, dialogues, and probes are in English, and all user profile attributes (names, ages, occupations) are fully synthetic with no personally identifying information.
The 60 RL task sets are stratified along three axes, namely conversation length, information density, and distractor ratio, spanning six length tiers (Table~\ref{tab:data-scale}) so policy optimization encounters diverse horizons and pacing.

\paragraph{Rollout Budget and Quality Control.}
During RL rollouts, conversations are packed into 1024-token chunks under the same turn-preserving packing rule and updated via the identical three-stage pipeline (Section~\ref{sec:method:pipeline}), evaluated by the QA and shape rewards defined in Section~\ref{sec:method:reward}.
Quality control combines automated schema and fact-chain consistency checks with manual inspection of two task sets per length tier.

\begin{table}[t]
\centering
\caption{Stratification of the 60 RL task sets across length tiers.}
\label{tab:data-scale}
\small
\begin{tabular}{@{}lrrrr@{}}
\toprule
Tier & Turns & Chunks & \#Task sets & Probes \\
\midrule
L1 & 25 & 8 & 10 & 79 \\
L2 & 32 & 10 & 10 & 94 \\
L3 & 39 & 12 & 10 & 111 \\
L4 & 48 & 15 & 10 & 135 \\
L5 & 62 & 20 & 10 & 182 \\
L6 & 80 & 25 & 10 & 181 \\
\bottomrule
\end{tabular}
\end{table}

\section{Prompts}
\label{app:prompts}

\paragraph{Decision Points and Context Scoping.}
The unified policy is queried at fixed JSON-only decision points.
Schema-wise updates cover claim splitting, directory selection, attribute selection, entry-level relation judgment, schema extension, and error recovery, whereas periodic maintenance covers schema maintenance and content maintenance.
A shared system prompt defines the three-tier memory model, all entry-level and schema-level relations, and the report-only rule prohibiting direct database edits.
Inputs at each decision point are scoped by design.
Claim splitting receives only the chunk text, directory selection receives directory names and descriptions, and attribute selection receives attribute names and descriptions within the chosen directories.
Entry-level relation judgment receives candidate entries and target attribute names while referencing claims solely by index.
Schema extension and periodic schema maintenance observe the structural view (node names, descriptions, and entry counts without entry values), whereas periodic content maintenance observes all \texttt{active} and \texttt{pending} entries together with the most recent chunk text.
The assistant prompt pairs the persona instruction with the frozen chunk-level memory view.

\paragraph{Query-Time Memory Rendering.}
At answering time, the agent navigates the directory index and then the attribute index of selected directories, assembling entries under deterministic formatting rules.
Selected attributes appear in policy-chosen order and entries within each attribute follow ascending identifier, one per line, formatted as \texttt{<id>: <value> (<status>, turn N[, superseded by <id>][, UNRESOLVED CONFLICT with <id>: <note>])}.
Source and wall-clock timestamps are omitted.
If no valid attribute is selected, the full hierarchy is exposed as a fallback so answerable queries are never dropped.

\paragraph{Reproduced Prompt Templates.}
Listings~\ref{lst:ingest-system}--\ref{lst:schema-maint} reproduce the four core prompts carrying relation semantics verbatim, keeping runtime template placeholders (such as \texttt{\{candidates\}}) intact.
Listing~\ref{lst:ingest-system} is the shared system prompt across schema-wise updates and periodic maintenance, Listing~\ref{lst:relation-decide} governs entry-level relation decisions, and Listings~\ref{lst:entry-maint}--\ref{lst:schema-maint} govern periodic content and schema maintenance.

\lstset{%
  basicstyle=\ttfamily\footnotesize,
  columns=fullflexible,
  keepspaces=true,
  breaklines=true,
  breakatwhitespace=true,
  breakindent=1.5em,
  frame=single,
  framerule=0.4pt,
  showstringspaces=false,
}

\begin{lstlisting}[caption={Shared system prompt defining the memory model, entry-level relations, schema-level relations, and report-only rule.}, label={lst:ingest-system}]
You are the memory manager of an AI assistant. Across this conversation you will be asked, step by step, to maintain the assistant's long-term memory: split what the user said into atomic claims, decide where each claim belongs, name the relation between a claim and the entries already stored, and revise the tree itself when it no longer fits.

**Every step asks you for a relation or a placement, never for an action.** You never create, archive, delete, rename or link anything yourself -- the operation is derived from the relation you name by a fixed rule table. Naming the relation precisely is the whole job.

Each step gives you its own inputs and its own output format. Answer only the step you were just asked; earlier answers stay valid and are referred to by index.

The memory is a three-layer tree.

- A **directory** is a domain of the user's life ("Work", "Diet", "Travel"). Never a single project, object, or event.
- An **attribute** is **one kind of fact** inside a directory ("Employer", "Age").
- An **entry** is one value of that fact. The entries under an attribute are that same fact's successive values: an attribute "Age" holds 24, then 25, then 26.

The consequence you will need at every step: a claim belongs in an existing attribute only when it is **another value of the very fact that attribute already tracks** -- not merely when it is on the same topic. Being about the same area of life is not enough.

Retrieval works off descriptions, so a description says what the node holds ("companies the user has worked at"), not what it is called.

## Relations Between Two Facts

Whenever you are asked for the relation between a newer side and an older stored entry, it is exactly one of these seven:

- **no_relation** -- different thing entirely.

- **reinforces** -- the same fact said again, adding nothing new. This does NOT create a second entry. If the newer side carries anything the stored entry does not already say -- a number, date, time, amount, duration, count, name, or any added qualifier -- you **must** output "merged_value": the stored value and the new detail combined into one sentence. Leaving "merged_value" out asserts that the newer side adds nothing at all.

- **temporal_supersedes** -- the newer side replaces the old value, and **the old value was true when it was said**. Surface cues: "now", "just started", "last week I moved", "since then", "these days". The old value stays in memory as history.

- **retroactive_corrects** -- the newer side corrects the old value, and **the old value was never true**. Surface cues: "actually", "I misspoke", "sorry, I meant", "that was wrong", "I confused it with". The difference from temporal_supersedes is not how recent the newer side is, it is whether the old statement was ever true.

- **later_rejected** -- **the direction is reversed**: the newer side is the one that is wrong, and the old entry still holds. Use it when the old entry is better evidenced and the newer side contradicts it. Example: the entry says "allergic to soy", stated twice, and the newer side says "can eat tofu" -- tofu is soy, the allergy is better evidenced, so the newer side is rejected, not the entry. Do not use it merely because the newer side is newer; that is temporal_supersedes.

- **unresolved_conflict** -- the two cannot both be true, and nothing tells you which one holds. Both were asserted, neither was retracted. Use this instead of guessing.

- **conditional_coexistence** -- both are true, under different conditions, time ranges, or about different people/objects ("vegetarian on weekdays" and "eats meat on weekends"). Put the condition in "note".

Constraints, per newer side:
- If any relation is "later_rejected", that side may not also get temporal_supersedes, retroactive_corrects or conditional_coexistence -- something that is wrong cannot also replace or extend something.
- "reinforces" cannot appear together with any of the replacing relations.
- Only reference entry ids that were listed in the step that asks you. Ids are shaped like `e1`, `e2`, `e17`, and must be copied verbatim from the `- <id>:` prefix. A turn number, an attribute name, or a placeholder like "no_entry" is not an id. **If nothing was listed, or nothing listed is about this fact, do not invent one** -- an empty relation list already means "new independent fact".
- If you cannot justify which side is current, use "unresolved_conflict" rather than guessing.

## Relations About The Structure Itself

- **needs_attribute** -- the right directory exists but this dimension is missing. Give the directory (copied exactly), a new attribute name, and a one-line description.
- **needs_directory** -- a whole new area of the user's life. Give a new directory name and a one-line description. A new directory almost always needs at least one needs_attribute alongside it. Prefer needs_attribute: a new directory for something that belongs under an existing one fragments the memory permanently.
- **same_thing** -- two nodes refer to the same underlying concept ("Company" / "Employer"). Give "a", "b", which name to "keep", and a "merged_description". Both must be the same kind of node: two directories, or two attributes. Merging is not lossy -- entries from the dropped node are appended to the kept one.
- **belongs_under** -- an attribute sits in the wrong directory ("Current Job" under "Personal" belongs under "Work").
- **unrelated** -- you looked at a suspicious pair and they are genuinely different. Saying so is useful: it records that the pair was considered.

Naming rules, everywhere: names you did not just create MUST be copied character-for-character from the structure you were shown. Do not invent, rename, translate, abbreviate or re-capitalize. Names are flat keys, never paths -- never write "Parent/Child".

You MUST output a single JSON object. No markdown fence, no explanation outside the JSON.
\end{lstlisting}

\begin{lstlisting}[caption={Entry-level relation decision prompt (\texttt{target}, \texttt{supported}, \texttt{relations}), populated per chunk with candidates, claims, and attribute names.}, label={lst:relation-decide}]
## Existing Entries
Each line is one stored entry, written as `- <id>: <value> (<state>)`. The parenthesis holds the entry's state and its links to other entries; the `turn N` inside it is **when the entry was recorded, not an id**. Never build a candidate_id out of a turn number.

{candidates}

## Claims To Decide
{claims}

## Attributes You Can Store Into
{attribute_names}

## Task
For each claim in the list above -- **referred to by its index, do not rewrite its text** -- give three things. This block is turn {turn}. There are exactly {n_claims} claims: output exactly {n_claims} objects, one per index, in the same order, and include the last one.

`target` -- which attribute the claim is stored in. If no listed attribute tracks this exact fact, set target to null and the structure will be extended in the next step.

`supported` -- judged **against the conversation block, not against your own claim text**: true if the user asserted it, false if it was never actually asserted (the assistant said it and the user neither confirmed nor objected, or the user only guessed at it).

`relations` -- link a listed entry only when you can state in one clause how it is the same fact as this claim; otherwise leave it out. **An empty list means the claim is a new independent fact, and it is the normal answer for a claim that states a new value or a new kind of fact.** Sharing a topic is not enough to link.

`unresolved_conflict` is not a default. Use it only when both sides are the same fact of the same attribute and neither was retracted; if you can tell which side is current, name that relation instead.

Every claim index must appear exactly once, and only indices you listed earlier.

## Output Format
```json
{
  "claims": [
    {
      "index": 1,
      "target": {"directory": "<dir name>", "attribute": "<attr name>"},
      "supported": true,
      "relations": [
        {"candidate_id": "<an id copied verbatim from the entries list, e.g. e2 -- never a turn number>", "relation": "<one of the seven>", "note": "<short reason or condition>", "merged_value": "<only for reinforces with more detail>"}
      ]
    }
  ]
}
```
\end{lstlisting}

\begin{lstlisting}[caption={Periodic content maintenance prompt for cross-attribute contradictions, duplicates, and expiry over all active and pending entries.}, label={lst:entry-maint}]
## Entries In Force
Every entry currently in force, across all attributes. Each line: [directory > attribute] id (status, turn N): value [existing links]
"pending" means it was never resolved against a conflicting entry.

{live_entries}

## Task
A single block can only ever compare a new fact against a few nearby entries. This is the only step with the whole picture, so what you are looking for is what a single block structurally cannot see. Three things:

1. **Contradictions across attributes.** Two entries in different attributes that cannot both be true ("allergic to soy" and "eats tofu weekly"; "lives in Boston" and "commutes to the Shanghai office"). Name the relation between them: put the newer entry in "entry_id" and the older one in "candidate_id".

2. **Duplicates.** Two entries that record the same fact, usually created before the attributes were merged. Use "reinforces" with the surviving entry as "candidate_id" and the duplicate as "entry_id"; add "merged_value" if the wording should be combined.

3. **Expired values.** A value that is no longer in force and has no replacement -- no newer entry supersedes it, so nothing marked it as history. Use **expire**, which is available only in this step and takes only "entry_id".

   Judge expiry by the **nature of the value**, not by how many turns have passed. Values that describe a temporary state expire ("currently reading X", "working on the Q3 deck this week", "at the airport"). Values that describe something stable do not ("allergic to soy", "born in Chengdu", "has a Master's degree"), no matter how long ago they were stated. The turn numbers are a weak hint, not the criterion.

   Do not expire an entry just because it is old. A wrongly expired stable fact is invisible to every later question.

- Everything other than "expire" takes both "entry_id" (the newer side) and "candidate_id" (the older side).
- Entries already linked to each other do not need the same link again.
- An empty list is a valid answer.

## Output Format
```json
{
  "relations": [
    {"relation": "unresolved_conflict", "entry_id": "<newer id>", "candidate_id": "<older id>", "note": "<what contradicts>"},
    {"relation": "reinforces", "entry_id": "<duplicate id>", "candidate_id": "<surviving id>", "merged_value": "<combined wording, optional>"},
    {"relation": "expire", "entry_id": "<id>", "note": "<why this value is no longer in force>"}
  ]
}
```
\end{lstlisting}

\begin{lstlisting}[caption={Periodic schema maintenance prompt for merging near-synonyms and splitting concentrated directories over the structural view.}, label={lst:schema-maint}]
## Current Structure
The schema below was grown one block at a time without a global view, so it may be uneven either way. Each line is a node, with its description and entry counts. Entry values are omitted -- you are reorganizing the structure, not the content. Attributes are listed alphabetically within each directory, so near-duplicate names appear next to each other.

{structure_view}

## Task
Compare the largest directory's attribute count with the number of directories.

- Directory count bigger -> fragmented. Merge genuine redundancy with **same_thing**.
- Largest directory bigger (concentrated) -> the attributes are piled under too few directories. Split them: name one or more sub-topics with **needs_directory**, then use **belongs_under** to move the attributes of each sub-topic into it. Aim for directories that each hold several attributes and are roughly even in size -- not one directory holding most of them, and not a directory per attribute. This applies even when there is only one directory: a single directory holding everything is the case that most needs splitting. Group by what the attributes are about, and only split along real sub-topic boundaries. **List every needs_directory before the belongs_under that moves into it.**

Redundancy worth merging: singular/plural pairs, synonyms, one name inside another, an over-specific attribute that is really an instance of a general one. Never merge two genuinely different dimensions.

If the same attribute name exists under several directories, add "keep_directory" / "drop_directory" / "source_directory" so the pair is unambiguous.

An empty list is a valid answer only when no two names are genuinely redundant and the directories are already even.

## Output Format
```json
{
  "relations": [
    {"relation": "needs_directory", "name": "<new sub-topic dir>", "description": "<what it holds>"},
    {"relation": "same_thing", "a": "<name>", "b": "<name>", "keep": "<name>", "merged_description": "<what the kept node holds>"},
    {"relation": "belongs_under", "attribute": "<attr>", "directory": "<dir>"},
    {"relation": "unrelated", "a": "<name>", "b": "<name>"}
  ]
}
```
\end{lstlisting}

\end{document}